\documentclass[letterpaper]{article} %
\usepackage[preprint]{aaai2027}  %
\usepackage[hyphens]{url}  %
\usepackage{graphicx} %
\usepackage{natbib}  %
\usepackage{caption} %
\usepackage{algorithm}
\usepackage{algorithmic}
\usepackage{amsmath}
\usepackage{amssymb}
\usepackage{multirow}
\newtheorem{lemma}{Lemma}
\usepackage{newfloat}
\usepackage{listings}
\DeclareCaptionStyle{ruled}{labelfont=normalfont,labelsep=colon,strut=off} %
\floatstyle{ruled}
\newfloat{listing}{tb}{lst}{}
\floatname{listing}{Listing}
\usepackage{booktabs}
\usepackage{xcolor}
\definecolor{promptbg}{gray}{0.96}
\definecolor{promptframe}{gray}{0.70}
\lstdefinestyle{promptbox}{basicstyle=\footnotesize\ttfamily,backgroundcolor=\color{promptbg},frame=single,rulecolor=\color{promptframe},framesep=6pt,numbers=none,breaklines=true,breakindent=0pt,columns=fullflexible,keepspaces=true,xleftmargin=4pt,xrightmargin=4pt,aboveskip=7pt,belowskip=3pt}
\makeatletter
\g@addto@macro\normalsize{\setlength\abovedisplayskip{12pt plus 2pt minus 1pt}\setlength\belowdisplayskip{12pt plus 2pt minus 1pt}\setlength\abovedisplayshortskip{8pt plus 2pt}\setlength\belowdisplayshortskip{8pt plus 2pt minus 1pt}}
\makeatother
\title{LLM-Assisted Exploration of Equally Good Concept Bottleneck Models}
\author{
    Haosen Shi\textsuperscript{\rm 1}\equalcontrib,
    Sichao Li\textsuperscript{\rm 2}\equalcontrib,
    Sai Ma\textsuperscript{\rm 3},
    Chudi Zhong\textsuperscript{\rm 4}\corresponding
}
\affiliations{
    \textsuperscript{\rm 1}Xi'an Jiaotong-Liverpool University\\
    \textsuperscript{\rm 2}The University of Sydney\\
    \textsuperscript{\rm 3}The Australian National University\\
    \textsuperscript{\rm 4}University of North Carolina at Chapel Hill\\
    Haosen.Shi24@student.xjtlu.edu.cn, sichao.li@sydney.edu.au, sai.ma@anu.edu.au, chudi@unc.edu
}

\begin{document}

\maketitle

\begin{abstract}
Interpretability is essential for high-stakes scenarios as it allows users to verify models' decision making process. Concept bottleneck models (CBMs) provide such interpretability by making predictions from intermediate, human-understandable concepts. Recent methods use large language models (LLMs) to automatically construct concept vocabularies and build CBMs with scalability and transparency. However, they typically produce a single model through a deterministic pipeline, overlooking the diversity and complementary information available within large concept spaces. In this work, we introduce PluralCBM, a diversity-regularized joint-training framework for discovering semantically distinct yet comparably accurate CBMs within LLM-generated concept spaces. We evaluate the coverage and validity of the resulting concept spaces across two text classification tasks. Empirically, our method exhibits more semantically distinct decision-making rationales than existing baselines across four practical high-stakes tasks in medicine, finance, and content safety, allowing users to audit and steer model behavior.
\end{abstract}

\section{Introduction}
{Interpretability is particularly important in high-stakes domains, where users need to inspect, troubleshoot, and intervene in a model’s decision process \citep{rudin2019stop}. Concept bottleneck models (CBMs) provide such transparency by making predictions through intermediate, human-understandable concepts \citep{koh2020concept}. In text classification, recent work has further reduced the cost of constructing CBMs by using large language models (LLMs) to automatically generate concept vocabularies, avoiding the need for extensive manual concept annotation \citep{ludan2023interpretable,sun2025concept}.}

{However, interpretability alone does not ensure that the learned decision logic is appropriate \citep{li2024exagree}. A CBM may rely on a concept that is spurious, misleading, or unsuitable for a particular deployment context \citep{margeloiu2021concept,huang2024concept}. Although the concept bottleneck makes such problems visible, correcting them is not necessarily straightforward. Removing or intervening on a problematic concept \citep{koh2020concept} changes the model’s learned decision rule and may degrade predictive performance (supplement), while retraining provides no guarantee of recovering an equally accurate model that avoids the same concept \citep{d2022underspecification}. When only one CBM is available, users may therefore be able to identify a problematic rationale without having a reliable alternative to deploy. This motivates moving from a single interpretable model to a set of comparably accurate CBMs that reach their predictions through different concept-based rationales.
}

{The \emph{Rashomon effect} provides a natural foundation for constructing such alternatives. It describes that for a given dataset, many different models from a function class can achieve nearly identical predictive performance \cite{breiman2003statistical, rudin2024position}. The collection of these near-optimal models is called the Rashomon set. Prior work has characterized Rashomon sets for several sparse interpretable model classes such as logical models \citep{xin2022exploring, babbarfalling, molero2026fast} and generalized additive models \cite{zhong2023exploring} and has recently extended this perspective to concept-based neural networks \cite{li2024exploring, feng2025many}, showing that similarly accurate vision CBMs can exhibit different concept reliance. %
}

{In this paper, we study whether the Rashomon set can also be constructed for text classification. Modern LLMs can automatically propose human-understandable concepts \citep{yang2023language,ludan2023interpretable,sun2025concept} and provide access to a much broader space of candidate rationales (Q1). This flexibility, however, raises new challenges. First, an LLM-generated vocabulary is neither unique nor stable (Q1). Variation across LLMs and generation seeds can reveal genuinely complementary concepts, but it can also introduce sampling artifacts, paraphrases, semantic redundancy, and concepts that are weakly grounded in the data (supplement). Diversity in the generated vocabulary therefore does not by itself establish meaningful diversity in model reasoning. Second, even after constructing a broad concept pool, independently trained CBMs may repeatedly select the same predictive concepts, and diversity in concept activations does not directly control which concepts the classifier ultimately relies on (Table~\ref{tab:main}). Constructing a meaningful Rashomon set for text CBMs therefore requires both distinguishing useful concept-space variation from generation noise and inducing diversity in the decision-relevant concept supports of comparably accurate models.}

\begin{figure*}[t!]
    \centering
    \includegraphics[width=\textwidth]{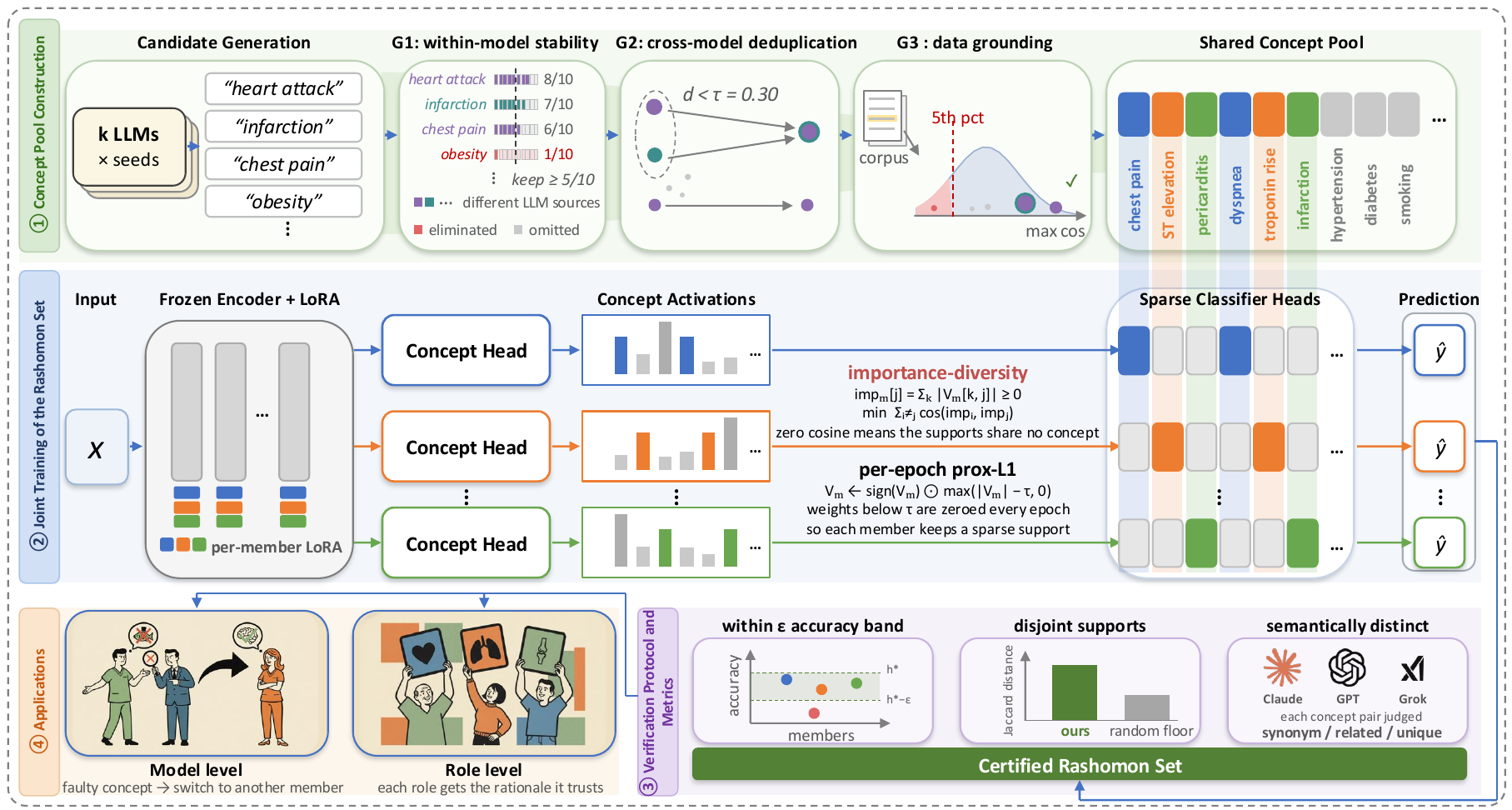}
    \caption{Framework overview. (1)~A wide concept pool is generated by multiple LLMs and filtered through three gates: seed stability, cross-LLM deduplication, and data grounding. (2)~The $M$ members share a frozen encoder with per-member LoRA and sparse classifier heads; an importance-diversity term and a per-epoch proximal-$L_1$ step drive their concept supports pairwise disjoint. (3)~The set is verified as equally accurate (within the $\epsilon$ bound), non-trivially disjoint (above the random floor), and semantically distinct. (4)~The certified set is used at the model and role levels.}
    \label{fig:pipeline}
\end{figure*}

{To address these challenges, we introduce \textbf{PluralCBM}, a framework for constructing a Rashomon set of text CBMs. PluralCBM first aggregates candidate concepts from multiple LLMs and filters them for cross-seed stability, semantic redundancy, and grounding in the training corpus, producing a broad but quality-controlled concept pool. It then jointly trains multiple CBMs with a shared frozen backbone and member-specific adapters, concept heads, and classifier heads. Unlike previous work \citep{feng2025many}, PluralCBM regularizes the per-concept importance, encouraging different members to rely on different concept supports. Across four high-stakes text-classification datasets in healthcare, finance, and content safety, PluralCBM constructs sets of CBMs with comparable predictive accuracy and disjoint concept supports. Semantic evaluation further shows that the resulting concept supports are not merely composed of synonymous concept phrases. With the constructed set of good CBMs, we illustrate how these alternative models can support audit-driven switching away from a problematic concept and role-aligned selection among comparably accurate models. }

\section{Related Work}

\noindent\textbf{Concept bottleneck models (CBMs).} A CBM first predicts human-understandable concepts from the input and then uses them to predict the label, allowing users to inspect the decision process \citep{koh2020concept}. Most CBM research has focused on vision, including richer concept representations, concept uncertainty and dependencies, and concept intervention \citep{espinosa2022concept,kim2023probabilistic,vandenhirtz2024stochastic,xu2024energy}. Recent vision-language approaches reduce the need for manual concept annotation \citep{oikarinen2023label,yang2023language}. As text classifiers are increasingly used in high-stakes settings, recent work has extended CBMs to text using LLM-generated concepts \citep{ludan2023interpretable,sun2025concept}. TBM iteratively generates concepts during training \citep{ludan2023interpretable}, whereas CB-LLM generates a concept vocabulary with an LLM and learns a sparse classifier over embedding-based concept scores \citep{sun2025concept}. Existing text-CBM methods \citep{ludan2023interpretable,sun2025concept}, however, return a single model and do not examine whether multiple comparably accurate models can rely on different concept supports.

\noindent\textbf{Rashomon sets and model multiplicity.} 
The Rashomon effect refers to the phenomenon that many models within a function class can achieve nearly identical predictive performance on the same dataset \citep{breiman2003statistical}. The collection of such models is known as the Rashomon set \citep{fisher2019all,semenova2022existence, lipractical}. Prior work has studied the size and structure of this set \citep{semenova2023path} and developed methods for constructing or exploring Rashomon sets for logical models \citep{xin2022exploring, babbarfalling, molero2026fast}, linear models \citep{zhong2023exploring}, and neural networks \citep{hsu2024dropout,donnelly2025rashomon,eerlings2026diverse,feng2025many}. Access to the Rashomon set has enabled analyses of predictive multiplicity \citep{marx2020predictive,hsu2022rashomon,watson2023predictive,black2022model}, variable importance and explanation stability \citep{fisher2019all,dong2020exploring,donnelly2023rashomon,turbal2026ellice}, and flexible and trustworthy model selection \citep{langlade2025fairness,hsu2026rashomon}. Most closely related to our work, \citet{feng2025many} study the Rashomon set of vision CBMs. However, their work focuses on vision tasks with predefined concepts and promotes diversity in the learned concept representations, whereas we study text CBMs with LLM-generated concept spaces and more importantly directly target disjoint, sparse concept supports in the classifier heads.

\section{Methodology}

PluralCBM proceeds in three stages (Figure~\ref{fig:pipeline}): it first constructs a broad, quality-controlled concept pool, then jointly trains $M$ CBMs by directly encouraging pairwise-disjoint concept supports in their classifier heads, and finally verifies that the resulting members satisfy the Rashomon bound and are semantically distinct.%

\noindent\textbf{Problem Setup.}
We consider a $K$-class text classification problem with a shared pool of $J$ concepts. A CBM maps an input $x$ to concept activations $\hat{c} \in \mathbb{R}^J$ and then predicts class logits through a linear classifier head $V \in \mathbb{R}^{K \times J}$. Following previous work \citep{fisher2019all}, given a reference model $h^*$ and a tolerance $\epsilon$, we define the empirical accuracy-based Rashomon set as:
$R_{\text{set}}(\epsilon) 
=
\left\{
h:
\mathrm{acc}_{\mathrm{val}}(h)
\geq
\mathrm{acc}_{\mathrm{val}}(h^*)-\epsilon
\right\}$, where $\mathrm{acc}_{\mathrm{val}}(h)$ is the classification accuracy of $h$'s label predictions on a held-out validation split, and $h^*$ is the single best CBM obtained from the same training pipeline. We construct a set of $M$ CBMs, i.e., $\{h_m\}_{m=1}^{M}$, and refer to each $h_m$ as a
\emph{member}. %

Although a member's complete decision function depends on both its concept encoder and classifier head, we focus on multiplicity in the concepts used at the decision layer. 
For member $h_m$ with classifier head $V_m$, we define the global importance of concept $j$ as
\begin{equation}
    \label{eq:imp}
    \mathrm{imp}_m[j] = \sum_{k=1}^K \left| V_m[k, j] \right|.
\end{equation}
Its classifier-level concept support is $\mathrm{supp}(m) = \{ j : \mathrm{imp}_m[j] > 0 \}$ which contains the concepts assigned a nonzero classifier weight for at least one class. 
We treat $\mathrm{supp}(m)$ as the member's global concept-based rationale. We refer to variation in these supports across members of the Rashomon set as \emph{rationale multiplicity}. %

Our goal is to construct a set of CBMs that (i) all members belong to the Rashomon set for a small $\epsilon$; (ii) their classifier-level concept supports are pairwise disjoint, $\mathrm{supp}(m) \cap \mathrm{supp}(m') = \varnothing, \forall m\neq m'$; and (iii) the concepts in these supports are semantically distinct. We evaluate each requirement in the Experiments section.

\subsection{Stage 1: Concept Pool Construction}

Constructing CBMs with disjoint concept supports requires a sufficiently broad pool of candidate concepts. A single LLM generation may provide only an incomplete and unstable view of the concept space (Q1). Repeated generations from the same LLM help distinguish reproducible concepts from incidental ones \citep{wang2023selfconsistency,manakul2023selfcheckgpt}. We therefore prompt multiple LLMs to generate candidate concepts for each class over ten random seeds, using the same few-shot prompt and fixed generation parameters. We then process the resulting candidates through three gates that address generation instability, semantic redundancy, and weak grounding in the training data.

\noindent\textbf{Gate 1: within-model stability:} Concepts generated by an LLM may vary across random seeds, and those that appear in only a small number of generations may reflect sampling noise. For each LLM and class, we therefore pool the concepts generated across the ten random seeds and identify semantically recurring concepts through agglomerative clustering of their \texttt{all-mpnet-base-v2} embeddings \citep{song2020mpnet,reimers2019sentence}. We use cosine distance, average linkage, and a distance threshold of $0.30$. We retain a cluster if it contains candidate concepts generated under at least five of the ten random seeds, and use its medoid as the representative concept.

\noindent\textbf{Gate 2: cross-model deduplication:} 
After stability filtering, different LLMs may still generate semantically equivalent concepts. For each class, we pool the representative concepts retained from all LLMs and cluster them using the same embedding model and clustering configuration as in Gate~1. For each resulting cluster, we retain its medoid as the representative concept.

\noindent\textbf{Gate 3: data grounding:} We assess whether each remaining concept is grounded in the training data by embedding the concept and all training texts, computing its maximum cosine similarity to training examples. Concepts whose maximum similarity falls below the fifth-percentile threshold are removed, as are concepts containing fewer than two words.

The retained concepts form the shared concept pool $\mathcal{C}=\{c_j\}_{j=1}^{J}$, and the per-class counts at each gate are in the supplement. Following the official CB-LLM implementation~\citep{sun2025concept}, we construct the concept activation matrix by computing the cosine similarity between each retained concept and each training text. This matrix provides the concept-level targets used to train the CBM members.

\subsection{Stage 2: Joint Training of the Rashomon Set}

Given the shared concept pool, we jointly train $M$ CBMs to achieve
comparable predictive performance while encouraging sparse, pairwise-disjoint supports at the decision layer.

Following the multi-member architecture of \citet{feng2025many}, 
the $M$ members share a frozen pretrained encoder with output dimension $d$, while each member $m$ has its own LoRA adapters
$\mathcal{A}_m$~\citep{hu2022lora}, concept head
$W_m \in \mathbb{R}^{J \times d}$, and classifier head
$V_m \in \mathbb{R}^{K \times J}$. For an input $x$, member $m$ passes
the input through the shared encoder with its own LoRAs activated. Let $z_m(x) \in \mathbb{R}^{d}$ denote the resulting \texttt{[CLS]} representation, where $d$ is the dimension of the encoder's hidden representation. The member then computes the predicted concept activations as $\hat{c}^{(m)}(x) = W_m z_m(x)$ and the class-logit vector as $V_m \hat{c}^{(m)}(x)$.

Following the multi-member minimax training framework of \citet{feng2025many}, we jointly optimize the member-specific parameters $\{\mathcal{A}_m, W_m, V_m\}_{m=1}^{M}$ using an objective that combines label and concept prediction, and diversity across members. We retain the overall objective structure of prior work, but introduce different concept and diversity losses to directly encourage sparse and disjoint concept supports: 
\begin{equation}
    \label{eq:total}
    \mathcal{L}_{\mathrm{total}} = \max_m \mathcal{L}_y^{(m)} + \lambda \left( \max_m \mathcal{L}_c^{(m)} -  \frac{\alpha}{M} \sum_m \mathcal{L}_{\mathrm{div}}^{(m)} \right),
\end{equation}
where $\mathcal{L}_y^{(m)}$ is the cross-entropy loss for the label prediction of member $m$. The concept loss $\mathcal{L}_c^{(m)}$ measures the alignment between each member's predicted concept activations $\hat{c}^{(m)}(x)$ and a corrected target $\tilde{c}(x)$, which retains only the concepts of the example's own class and clips negative activations to zero,
\begin{equation}
\label{eq:closs}
\mathcal{L}_c^{(m)} = -\,\mathbb{E}_{x}\!\left[ \cos\!\big( \phi(\hat{c}^{(m)}(x)),\, \phi(\tilde{c}(x)) \big) \right],
\end{equation}
where $\phi$ centers a vector to zero mean and cubes it element-wise, emphasizing strongly activated concepts. The two maximum terms focus optimization on the member with the
largest task loss and the member with the largest concept loss,
respectively, forcing each member to achieve good prediction performance. $\lambda$ controls the overall contribution of the concept-level objectives, and $\alpha$ controls the strength of the diversity regularization.

For each member, we measure its reliance on concept $j$ using the nonnegative importance vector defined in Eq.~\eqref{eq:imp}. To encourage different members to rely on non-overlapping concepts, we define the diversity term as 
\begin{equation}
    \label{eq:div}
    \mathcal{L}_{\mathrm{div}}^{(m)} = 1 - \frac{1}{M-1} \sum_{m' \neq m} \cos \left( \mathrm{imp}_m, \, \mathrm{sg}\!\left[\mathrm{imp}_{m'}\right] \right),
\end{equation}
where $\mathrm{sg}[\cdot]$ denotes the stop-gradient operator.
Because the importance vectors are nonnegative, their cosine similarity has a direct interpretation in terms of support overlap.
\begin{lemma}
\label{lem:orth}
Let $u, v \in \mathbb{R}^{J}$ be non-negative and non-zero. Then $\cos(u, v) = 0$ if and only if $\mathrm{supp}(u) \cap \mathrm{supp}(v) = \varnothing$.
\end{lemma}
\noindent\textit{Proof.} Since $\|u\|, \|v\| > 0$, $\cos(u, v) = 0$ iff $\langle u, v \rangle = \sum_j u_j v_j = 0$. Each term $u_j v_j \geq 0$, so the sum vanishes iff no index $j$ is positive in both vectors, that is, the supports are disjoint. \hfill$\square$

However, cosine regularization alone does not guarantee exact zeros in the classifier weights. Two members may have low cosine similarity while still assigning small nonzero weights to some of the same concepts. To obtain explicit sparse supports, we apply an element-wise soft-thresholding operation to each classifier head at the end of every epoch:
\begin{equation}
    \label{eq:prox}
    V_m \leftarrow \mathrm{sign}(V_m) \odot \max \left( \left| V_m \right| - \tau, \, 0 \right).
\end{equation}
This operation is the proximal operator associated with the $L_1$ norm and sets coefficients with magnitude at most $\tau$ exactly to zero \citep{parikh2014proximal,beck2009fast}. We begin applying it after a two-epoch warm-up. The threshold $\tau$ controls the sparsity of the classifier heads and, consequently, the size of the resulting concept supports.

\begin{table*}[t]
    \centering
    {\small
    \renewcommand{\arraystretch}{0.93}
    \setlength{\tabcolsep}{3pt}
    \begin{tabular*}{\textwidth}{@{\extracolsep{\fill}} l cccc cccc @{}}
        \toprule
        & \multicolumn{4}{c}{Medical} & \multicolumn{4}{c}{CFPB} \\
        \cmidrule(lr){2-5}\cmidrule(lr){6-9}
        Methods & $D_{\mathrm{support}}$ (floor) & $\bar{S}$ & Shared & Acc. & $D_{\mathrm{support}}$ (floor) & $\bar{S}$ & Shared & Acc. \\
        \midrule
        LoRA black box          & --- & --- & --- & $.636{\pm}.005$ & --- & --- & --- & $.848{\pm}.002$ \\
        $h^*$ & --- & $484{\pm}144$ & --- & $.626{\pm}.003$ & --- & $328{\pm}117$ & --- & $.829{\pm}.005$ \\
        Rashomon CBM          & $.698{\pm}.011$ (.720) & $264{\pm}5$ & $58{\pm}4$ & $.605{\pm}.006$ & $.800{\pm}.013$ (.862) & $110{\pm}3$ & $15{\pm}3$ & $.806{\pm}.011$ \\
        Deep Ensemble    & $.566{\pm}.154$ (.556) & $359{\pm}97$ & $143{\pm}105$ & $.612{\pm}.005$ & $.907{\pm}.027$ (.881) & $96{\pm}19$ & $2{\pm}2$ & $.819{\pm}.006$ \\
        Dropout Rashomon        & $.514{\pm}.332$ (.520) & $354{\pm}167$ & $214{\pm}247$ & $.604{\pm}.012$ & $.598{\pm}.225$ (.603) & $239{\pm}117$ & $112{\pm}78$ & $.804{\pm}.013$ \\
        DivDis          & $.508{\pm}.324$ (.509) & $363{\pm}160$ & $215{\pm}243$ & $.596{\pm}.001$ & $.566{\pm}.226$ (.571) & $255{\pm}112$ & $126{\pm}87$ & $.813{\pm}.005$ \\
        Exclusive Lasso         & $.103{\pm}.146$ (.099) & $569{\pm}50$ & $512{\pm}131$ & $.591{\pm}.011$ & $.582{\pm}.411$ (.546) & $243{\pm}148$ & $154{\pm}211$ & $.789{\pm}.007$ \\
        \textbf{PluralCBM}           & $\mathbf{1.000{\pm}.000}$ (.945) & $\mathbf{62{\pm}18}$ & $\mathbf{0{\pm}0}$ & $.616{\pm}.002$ & $\mathbf{1.000{\pm}.000}$ (.952) & $\mathbf{42{\pm}12}$ & $\mathbf{0{\pm}0}$ & $.822{\pm}.002$ \\
        \midrule
        & \multicolumn{4}{c}{MTSamples} & \multicolumn{4}{c}{HateXplain} \\
        \cmidrule(lr){2-5}\cmidrule(lr){6-9}
        Methods & $D_{\mathrm{support}}$ (floor) & $\bar{S}$ & Shared & Acc. & $D_{\mathrm{support}}$ (floor) & $\bar{S}$ & Shared & Acc. \\
        \midrule
        LoRA black box          & --- & --- & --- & $.899{\pm}.017$ & --- & --- & --- & $.690{\pm}.007$ \\
        $h^*$ & --- & $487{\pm}138$ & --- & $.888{\pm}.014$ & --- & $89{\pm}2$ & --- & $.685{\pm}.002$ \\
        Rashomon CBM          & $.728{\pm}.109$ (.760) & $230{\pm}86$ & $59{\pm}51$ & $.842{\pm}.014$ & $.717{\pm}.172$ (.724) & $118{\pm}63$ & $37{\pm}43$ & $.664{\pm}.012$ \\
        Deep Ensemble    & $.668{\pm}.042$ (.643) & $324{\pm}22$ & $83{\pm}22$ & $.892{\pm}.007$ & $.828{\pm}.014$ (.818) & $90{\pm}1$ & $7{\pm}2$ & $.688{\pm}.003$ \\
        Dropout Rashomon        & $.605{\pm}.270$ (.600) & $321{\pm}166$ & $159{\pm}165$ & $.836{\pm}.016$ & $.732{\pm}.189$ (.737) & $112{\pm}66$ & $37{\pm}46$ & $.657{\pm}.017$ \\
        DivDis          & $.839{\pm}.004$ (.846) & $165{\pm}2$ & $13{\pm}4$ & $.834{\pm}.001$ & $.603{\pm}.194$ (.594) & $161{\pm}64$ & $69{\pm}45$ & $.669{\pm}.010$ \\
        Exclusive Lasso         & $.629{\pm}.203$ (.601) & $336{\pm}113$ & $123{\pm}130$ & $.832{\pm}.016$ & $.309{\pm}.437$ (.297) & $215{\pm}112$ & $197{\pm}138$ & $.652{\pm}.016$ \\
        \textbf{PluralCBM}           & $\mathbf{1.000{\pm}.000}$ (.931) & $\mathbf{80{\pm}2}$ & $\mathbf{0{\pm}0}$ & $.858{\pm}.004$ & $\mathbf{1.000{\pm}.000}$ (.914) & $\mathbf{46{\pm}16}$ & $\mathbf{0{\pm}0}$ & $.686{\pm}.002$ \\
        \bottomrule
    \end{tabular*}
    }
    \caption{Comparison on the four high-stakes tasks (mean $\pm$ standard deviation over three seeds), every method at its operating point: the largest support disjointness it reaches within a small validation-accuracy bound of its own peak. $D_{\mathrm{support}}$ is the mean pairwise Jaccard distance between concept supports ($1.0$ = no two members share a concept), with the analytic random floor at the observed support sizes in parentheses. $\bar{S}$ is the mean support size, Shared the number of concepts used by all members, and Acc. the test accuracy. Only PluralCBM reaches full disjointness with zero shared concepts on every task and seed.}
    \label{tab:main}
\end{table*}

\subsection{Stage 3: Verification Protocol and Metrics} {We evaluate the constructed set along three dimensions: predictive performance, support disjointness, and semantic distinctness.
\emph{Predictive performance:} For each dataset, we train a standard single CBM using the same
frozen backbone, concept pool, concept-scoring procedure, and classifier architecture and use it as the reference model $h^*$. We verify whether every member of the constructed set achieves a validation task accuracy no more than $\epsilon$ below that of $h^*$.
\emph{Support disjointness:} Using the obtained concept supports $\mathrm{supp}(m)$, we measure support disjointness using the mean pairwise Jaccard distance, i.e., $D_{\mathrm{support}} =
    \frac{2}{M(M-1)} \sum_{m<m'}
    \left(1-\frac{|\mathrm{supp}(m)\cap\mathrm{supp}(m')|}{|\mathrm{supp}(m)\cup\mathrm{supp}(m')|}\right).$
We also report the number of concepts shared by all members, $|\bigcap_{m=1}^{M}\mathrm{supp}(m)|$. Because sparse supports can appear disjoint even under random selection, we compare
$D_{\mathrm{support}}$ against a random-support reference based on the concept-pool size and observed support sizes. This distinguishes separation induced by our method from that expected from sparsity alone.
\emph{Semantic distinctness:} We use three LLM judges that were not involved in concept-pool construction to evaluate whether concepts used by different members are semantically redundant. For each pair of members, the judges compare every concept in one member's support against its closest-meaning concept in the other member's support and label each comparison as \emph{synonymous}, \emph{related}, or \emph{unique}. We report the synonym rate, the fraction of a member's support concepts that have a same-meaning counterpart in the other member's support, averaged over all member pairs and the three judges.
As a calibration check, each judge also compares a member's concept list with itself. A judge whose self-comparison does not reach a synonym rate of 1.0 is dropped from the reported numbers, though in practice all three judges reach 1.0 and none are dropped. The complete prompts and judge-level results are provided in the supplement.
}

\section{Experiments}

\noindent\textbf{Objective.} Our experimental design aims to address 3 questions: \textbf{Q1:} does aggregating and filtering concepts from multiple LLMs yield a broader and higher-quality vocabulary than a single LLM? \textbf{Q2:} does PluralCBM train comparably accurate members with fully disjoint, semantically distinct concept supports? \textbf{Q3:} how can practitioners use the constructed set in high-stakes decisions in practice?

\noindent\textbf{Datasets.} We validate the concept pool construction on two datasets: SST-2 sentiment~\citep{socher2013recursive} and AGNews topic classification~\citep{zhang2015character}. These datasets enable direct comparison with CB-LLM on both binary and multi-class tasks. We then evaluate PluralCBM on four high-stakes text-classification tasks where interpretability is important, spanning medical abstracts~\citep{schopf2022evaluating}, financial complaints (CFPB; \citealp{bureau2025consumer}), clinical transcriptions (MTSamples; \citealp{boyle2021medical}), and content safety (HateXplain; \citealp{mathew2021hatexplain}).%

\noindent\textbf{Baselines.} We compare PluralCBM with five baselines for constructing multiple CBMs. (1) \textit{Rashomon CBM} encourages diversity in the learned concept representations~\citep{feng2025many}. (2) \textit{Deep Ensemble} trains $M$ standard CBMs independently using different random initializations \citep{lakshminarayanan2017simple}. (3) \textit{Dropout Rashomon} applies member-specific concept dropout \citep{hsu2024dropout}. (4) \textit{DivDis} encourages diversity in the members' predicted label distributions~\citep{lee2022diversify}. (5) \textit{Exclusive Lasso} applies an $\ell_{1,2}$ regularizer that discourages different members from relying on the same concepts~\citep{zhou2010exclusive,campbell2017within}.
All methods use the same frozen backbone, shared concept pool, and concept-scoring procedure.

We additionally report a LoRA-based black-box classifier that bypasses the concept bottleneck and predicts labels directly from the adapted encoder representation. It serves as an accuracy reference for quantifying the performance cost introduced by the concept bottleneck and is not evaluated for concept-support diversity. Computation cost and training details are available in the supplement.

\subsection{Q1: Concept Pool Validation}

\begin{figure}[t]
    \centering
    \includegraphics[width=\columnwidth]{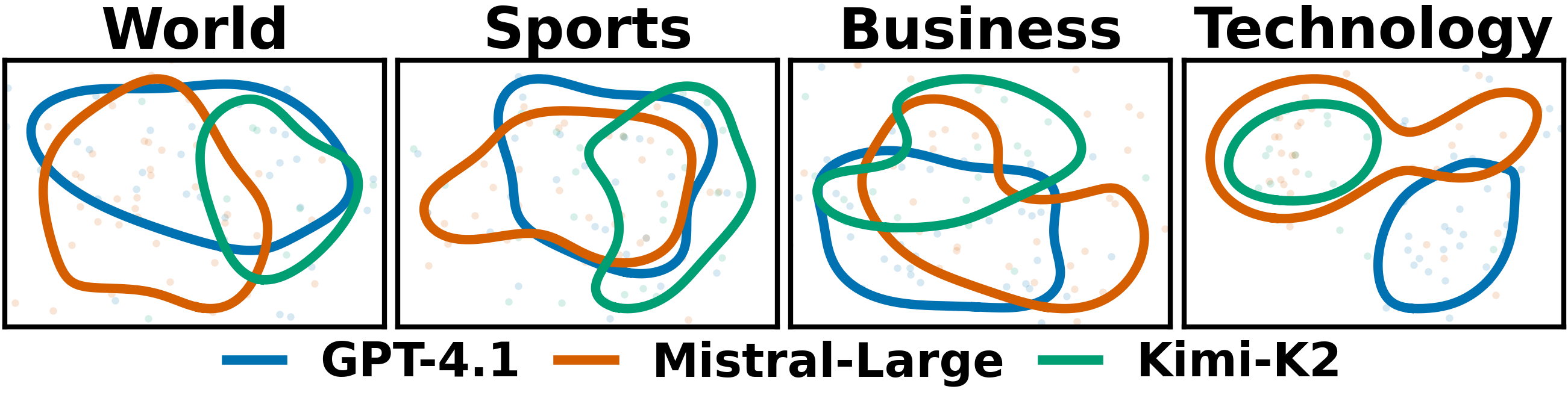}
    \caption{Two-dimensional coverage in concept space of the vocabularies that different LLMs generate across the four AGNews classes, shown for 3 representative LLMs; the version with all 11 is in the supplement.}
    \label{fig:coverage}
\end{figure}

The pool's premise, that a single LLM undersamples the concept space, holds quantitatively. Across LLMs the concept vocabulary varies 1.24 times as much as across seeds of one LLM (Figure~\ref{fig:coverage}), and about half of the concept clusters are proposed by a single LLM alone.

 \begin{table}[t]
    \centering
    {\small
    \renewcommand{\arraystretch}{0.93}
    \setlength{\tabcolsep}{1mm}
    \begin{tabular}{@{}p{3cm}ccccc@{}}
        \toprule
        Concept set  & Size & Accuracy & cov$\uparrow$ & mNN$\downarrow$ \\
        \midrule
        CB-LLM  & 216 & $0.9135 \pm 0.0004$ & 0.427 & 0.299 \\
        PluralCBM (partial)  & 216 & $0.9132 \pm 0.0011$ & 0.471 & {0.254} \\
        PluralCBM (full) & 568 & $\mathbf{0.9209 \pm 0.0015}$ & \textbf{0.853} & \textbf{0.084}  \\
        \bottomrule
    \end{tabular}}
    \caption{Pool validation on AGNews under an identical frozen pipeline. PluralCBM (partial) is a diversity-selected subset of our pool at CB-LLM's size; PluralCBM (full) is the entire pool. cov: concept-space coverage, higher is better; mNN: mean nearest-neighbor distance, lower is better.}
    \label{tab:pool}
\end{table}

Feeding the pool into the same frozen pipeline as a single LLM's vocabulary raises AGNews accuracy by 0.74 points over three seeds, with non-overlapping ranges (Table~\ref{tab:pool}). At a matched concept budget the gain disappears and the selection strategies tie, so the improvement comes from covering more of the concept space, not from smarter selection. The pool is also of high quality: a data-driven label-leakage scan finds no concept whose label-prediction AUC exceeds 0.90 on SST-2, and a panel of three out-of-pool LLM judges rates leakage at 1.3 out of 5 (full audit in the supplement).

\subsection{Q2: Rashomon Set Construction}

We compared PluralCBM with all baselines on the four high-stakes tasks, results shown in Table~\ref{tab:main}, and we make three observations as follows.

First, only PluralCBM reaches full disjointness. Its $D_{\mathrm{support}}$ is 1.000 with zero shared concepts on every task and every seed, well above the random floor at the matching support size. The baselines stay entangled or unstable: Rashomon CBM pushes the representation geometry apart while its supports stay entangled, and the rest hover around their random floors with large seed-to-seed swings.

Second, equal accuracy holds and the cost is clear. Our set mean stays within about one point of $h^*$ on Medical and CFPB, beats $h^*$ on HateXplain, and trails by 3.0 points only on MTSamples. The gap to the LoRA black box is 0.3--2.6 points except MTSamples at 4.1, whose 122-instance test set carries a binomial standard error of $\pm$3--4 points, so that gap sits within the noise. This is the cost of the concept bottleneck itself, and multiplicity adds almost nothing on top.

Third, the construction pushes apart the rationale, not the prediction. Members agree on the vast majority of instances while their rationales are fully disjoint: prediction disagreement is only the visible part of rationale disagreement (supplement). Two checks confirm the disjoint supports are semantically real: the calibrated judge panel gives a within-set synonym rate of 0.05--0.07 on the comparison tasks, and a cluster-merging sweep on the four high-stakes tasks leaves the disjointness intact (supplement). The conclusion also survives across four backbones~\citep{liu2019roberta,gao2021simcse,devlin2019bert,sanh2019distilbert}, a per-member concept scorer, and $M = 5$, with full results in the supplement.

\noindent\textbf{Ablation: sparsity and diversity.} Table~\ref{tab:alpha0} removes each ingredient in turn. Without the proximal $L_1$ step every member keeps the full pool, so the supports are identical and $D_{\mathrm{support}} = 0$. Without the diversity term the supports are sparse but overlapping, at $D_{\mathrm{support}}$ between $0.61$ and $0.76$, essentially the random floor, with dozens of concepts shared by every member. Only the full objective reaches exact disjointness with zero shared concepts, at accuracy comparable to either ablation: sparsity opens the combinatorial room, and the diversity term fills it disjointly.

\begin{table}[t]
\centering
\small
\renewcommand{\arraystretch}{0.93}
\setlength{\tabcolsep}{4pt}
\begin{tabular}{@{}ll ccc@{}}
\toprule
Task & Ablation & $D_{\mathrm{support}}$ & Shared & Acc. \\
\midrule
\multirow{3}{*}{Medical} & w/o $L_1$ & $0.000{\pm}.000$ & $604{\pm}0$ & $.614{\pm}.002$ \\
 & w/o diversity & $.739{\pm}.005$ & $43{\pm}4$ & $.598{\pm}.003$ \\
 & \textbf{PluralCBM} & $\mathbf{1.000{\pm}.000}$ & $\mathbf{0{\pm}0}$ & $.616{\pm}.002$ \\
\midrule
\multirow{3}{*}{CFPB} & w/o $L_1$ & $0.000{\pm}.000$ & $453{\pm}0$ & $.807{\pm}.004$ \\
 & w/o diversity & $.727{\pm}.237$ & $68{\pm}93$ & $.809{\pm}.007$ \\
 & \textbf{PluralCBM} & $\mathbf{1.000{\pm}.000}$ & $\mathbf{0{\pm}0}$ & $.822{\pm}.002$ \\
\midrule
\multirow{3}{*}{MTSamples} & w/o $L_1$ & $0.000{\pm}.000$ & $616{\pm}0$ & $.868{\pm}.016$ \\
 & w/o diversity & $.761{\pm}.116$ & $47{\pm}48$ & $.841{\pm}.003$ \\
 & \textbf{PluralCBM} & $\mathbf{1.000{\pm}.000}$ & $\mathbf{0{\pm}0}$ & $.858{\pm}.004$ \\
\midrule
\multirow{3}{*}{HateXplain} & w/o $L_1$ & $0.000{\pm}.000$ & $294{\pm}0$ & $.671{\pm}.004$ \\
 & w/o diversity & $.605{\pm}.195$ & $70{\pm}46$ & $.680{\pm}.006$ \\
 & \textbf{PluralCBM} & $\mathbf{1.000{\pm}.000}$ & $\mathbf{0{\pm}0}$ & $.686{\pm}.002$ \\
\bottomrule
\end{tabular}
\caption{Component ablation at $M{=}3$ (mean and standard deviation over three seeds). \textit{w/o $L_1$} keeps diversity but drops the proximal-$L_1$ step, \textit{w/o diversity} is the sparsity-only $\alpha{=}0$ arm. Only the full objective reaches exact disjointness, at comparable accuracy.}
\label{tab:alpha0}
\end{table}

\begin{figure}[t]
    \centering
    \includegraphics[width=0.88\columnwidth]{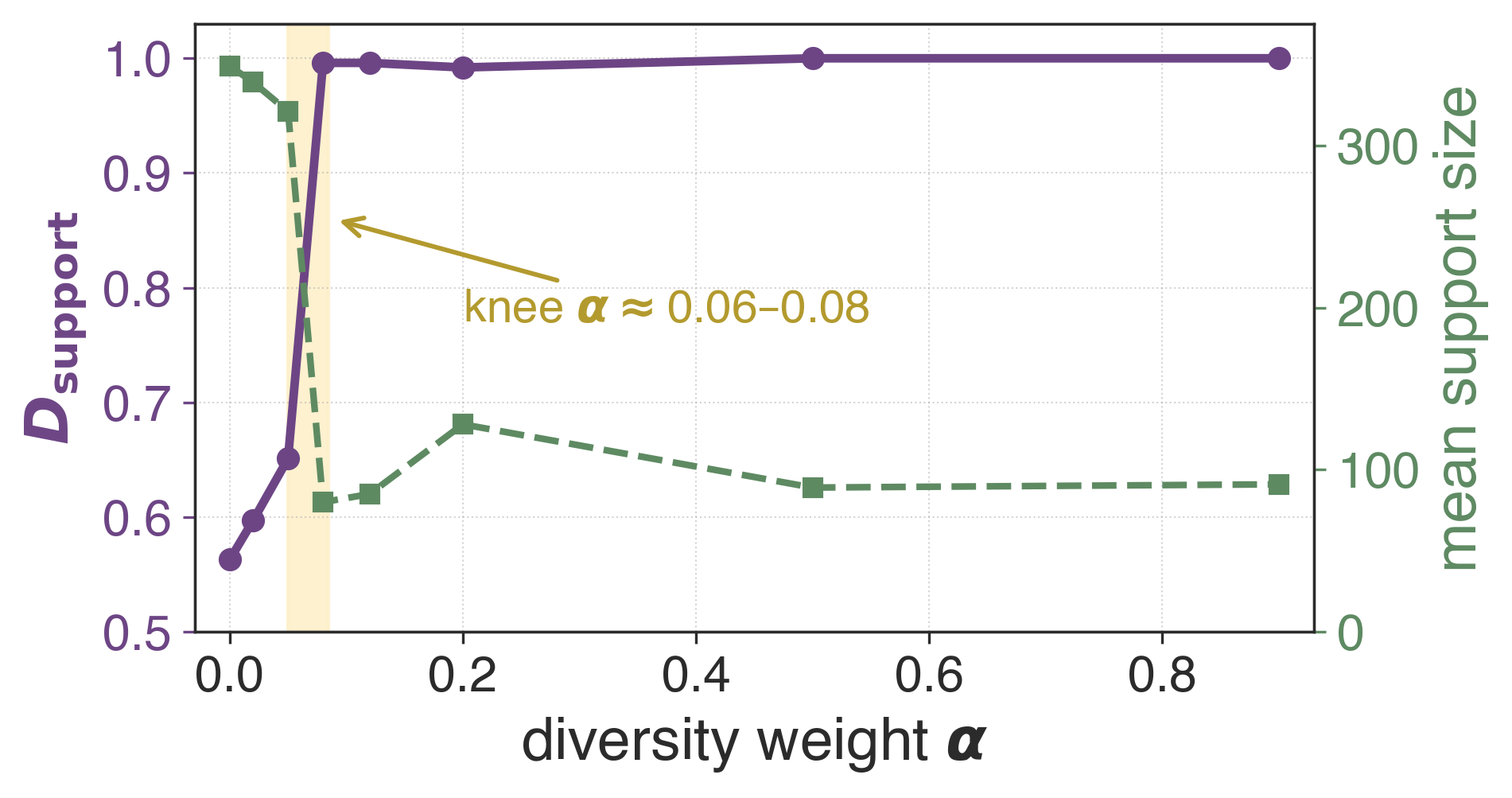}
    \caption{Sweeping a fixed diversity weight $\alpha$ on AGNews: $D_{\mathrm{support}}$ rises continuously to $1.0$ while every member's accuracy stays flat, so the degree of disjointness is tunable.}
    \label{fig:alpha}
\end{figure}

\begin{figure}[t]
    \centering
    \includegraphics[width=0.88\columnwidth]{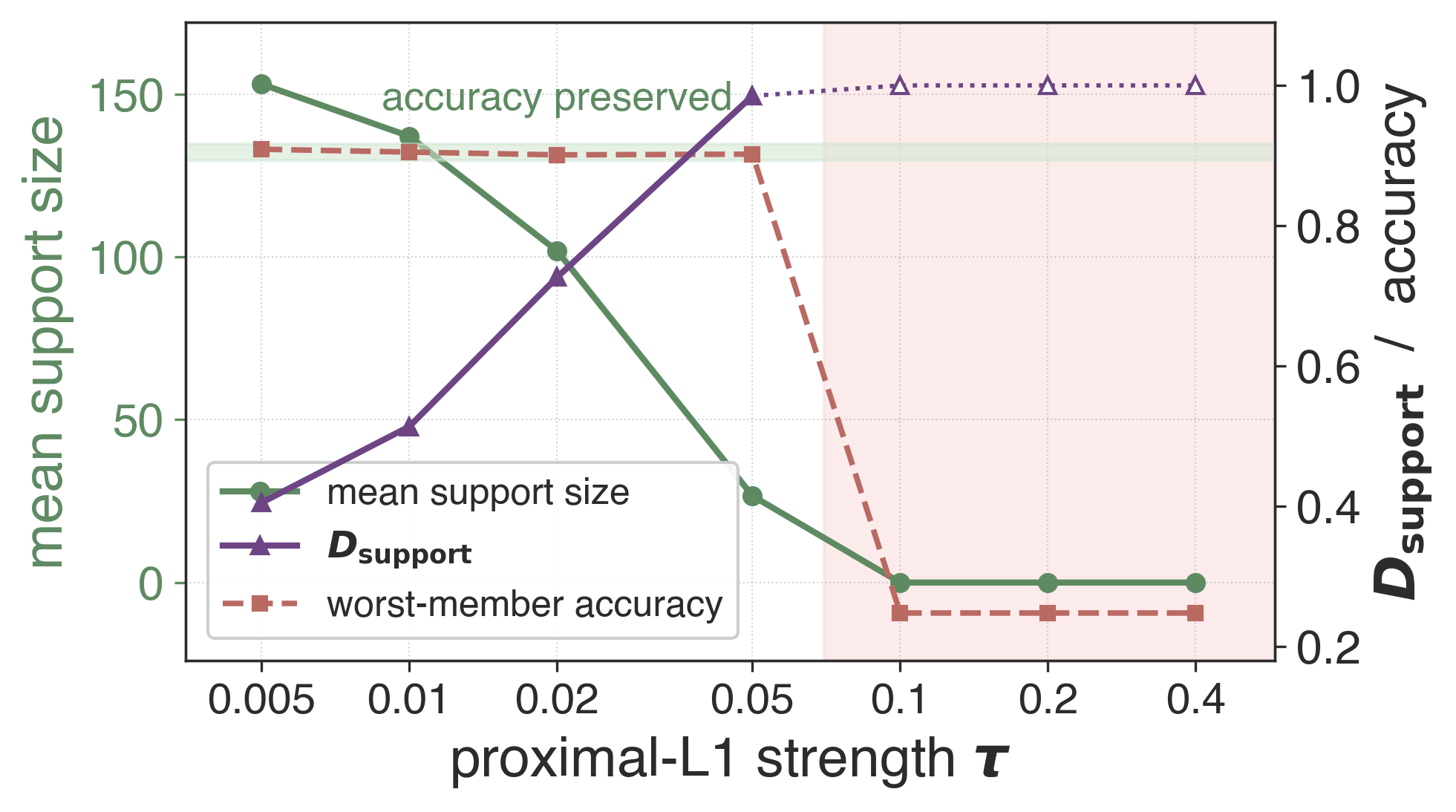}
    \caption{Sweeping the proximal-$L_1$ strength $\tau$ on AGNews: supports compress and $D_{\mathrm{support}}$ rises until a critical point, past which the support collapses and accuracy drops.}
    \label{fig:tau}
\end{figure}

\noindent\textbf{Ablation: the two hyperparameters.} To trace the trade-off behind the dynamic $\alpha$, we treat $\alpha$ as a fixed dial and sweep it from 0 to 1.0 on AGNews. With sparsity held fixed, $D_{\mathrm{support}}$ rises continuously from 0.56 to 1.0 (Figure~\ref{fig:alpha}) while every member's accuracy stays flat at 0.912--0.922, so the degree of disjointness is tunable. Fixing $\alpha$ and sweeping $\tau$ (Figure~\ref{fig:tau}), the mean support compresses from 153 to 27 and $D_{\mathrm{support}}$ rises monotonically with it; once $\tau$ crosses a critical point the support collapses and accuracy drops to chance, so sparsity both enables disjointness and sets where the trade-off begins. As a control, on three high-stakes tasks an $L_1$-only arm reaches at most the random floor, whereas ours exceeds the floor by 0.05--0.08, so disjointness is not a byproduct of ``stronger sparsity.''

\begin{figure}[t]
    \centering
    \includegraphics[width=.9\columnwidth]{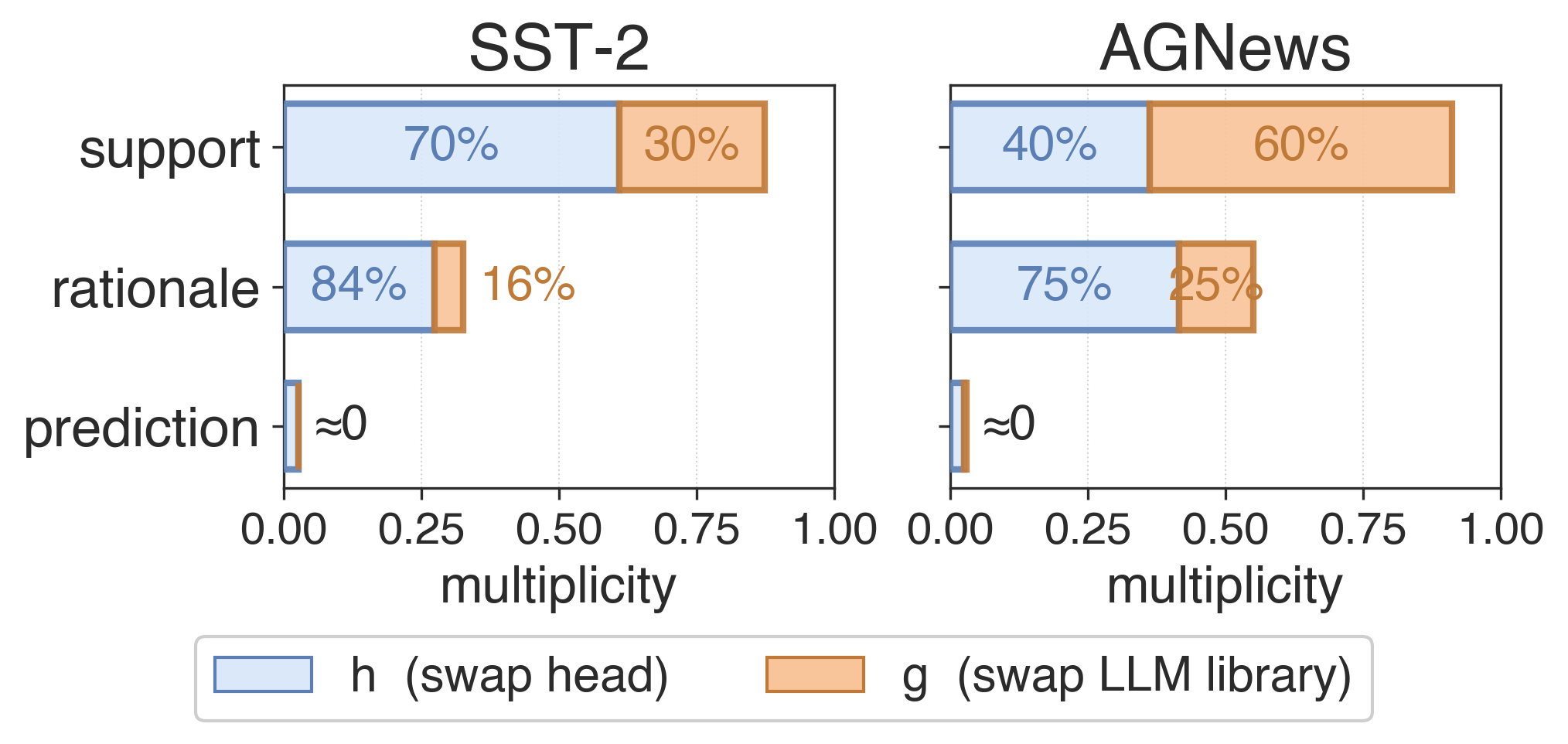}
    \caption{Separating the source of rationale multiplicity into swapping the classifier head ($h$) and swapping the LLM library ($g$), on three channels.}
    \label{fig:gh}
\end{figure}

\noindent\textbf{Where does multiplicity come from?} Rationale multiplicity has two upstream sources: changing the LLM library that generates the vocabulary ($g$) and changing the classifier head within a fixed library ($h$). We isolate them with a nested decomposition on SST-2 and AGNews: fixing the library and retraining only the head gives the inter-member distance attributable to $h$, changing both gives the total, and their difference approximates $g$'s increment. We measure three channels, the concept identities in the support, their semantics, and the final prediction, reading $h$ from the natural heads at $\alpha = 0$ (Figure~\ref{fig:gh}). The head dominates: $h$ accounts for most of the semantic and prediction channels on both tasks, so near-optimal heads within a single vocabulary already open up most of the rationale arbitrariness. The library is secondary and strongest at the concept-identity level, where its share rises from 30\% on the narrow task SST-2 to 60\% on the broad-topic AGNews (cross-library support distance 0.91 against 0.36 within a library; detail in the supplement).

\begin{figure}[t]
    \centering
    \includegraphics[width=0.85\columnwidth]{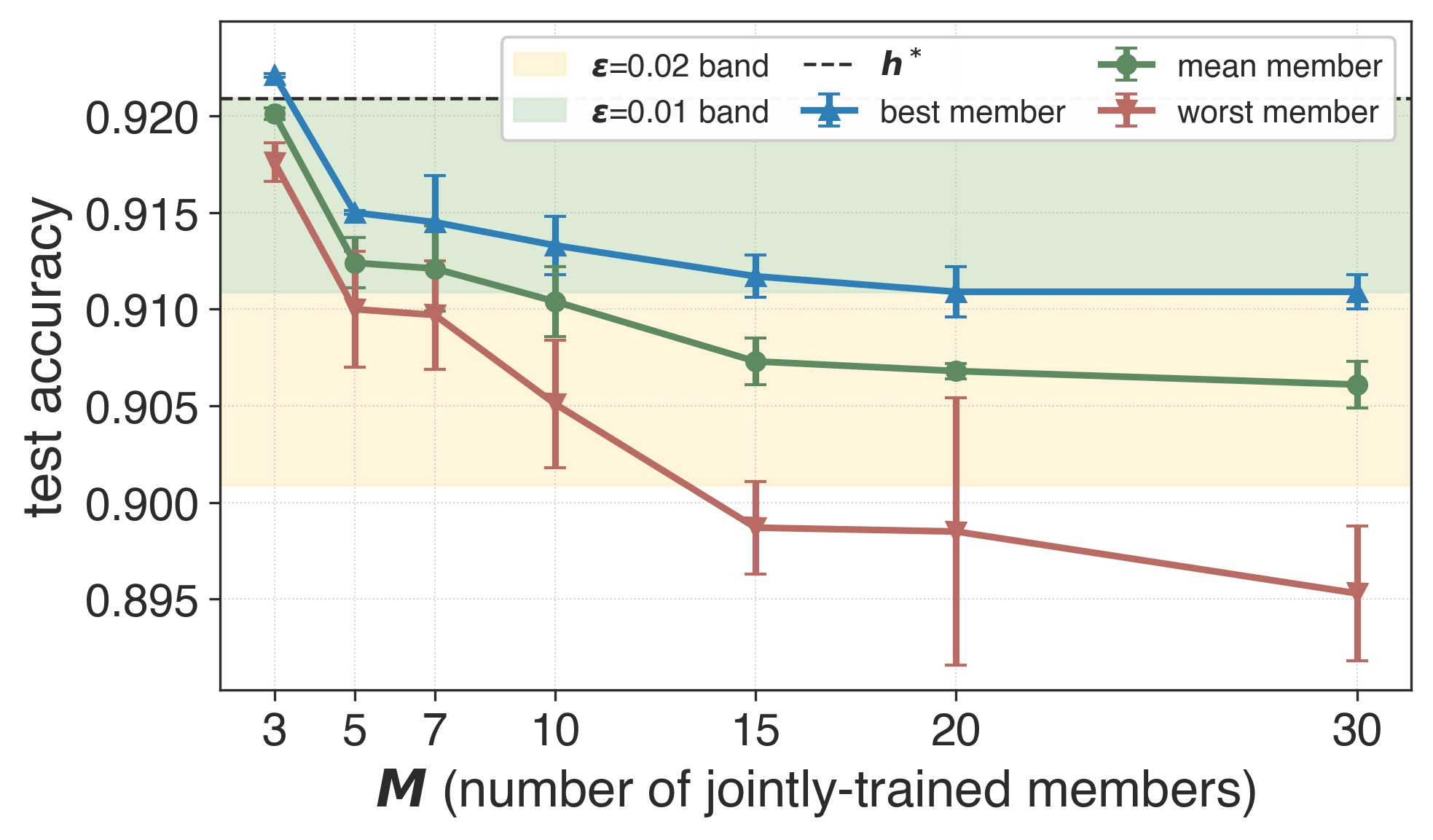}
    \caption{Scaling the set size on AGNews. $h^*$ is the empirical reference of a single model from the same pipeline, not a theoretical upper bound.}
    \label{fig:mscale}
\end{figure}

\noindent\textbf{Scaling the set size.} Extending $M$ from 3 to 30 within a single library, $D_{\mathrm{support}}$ never falls below 0.95 and reaches $0.975 \pm 0.001$ at $M = 30$ (Figure~\ref{fig:mscale}). Members spontaneously shrink their supports from 88 to 38 concepts to stay near-disjoint, and the worst member drifts out of the $\epsilon$ bound as $M$ grows: the pool's capacity naturally bounds the set size (supplement).

\subsection{Q3: Case Studies in High-Stakes Scenarios}

In deployment, an interpretable rationale is only useful if the team can act on it: retire a concept that an audit flags, or justify the same decision to stakeholders who trust different evidence. With a single CBM, either action means retraining, with no guarantee of recovering an equally accurate model; with a certified Rashomon set, both are actionable.

\noindent\textbf{Model level: audit-driven switching.} Auditing our own Medical model, its top concept for the cardiovascular class was \emph{fecal occult blood testing}, a colorectal-cancer screening test with no bearing on cardiovascular disease, yet its grounding score of 1.22 passes automated quality checks; only a human reader sees the mismatch. In a single-model pipeline this finding opens a retraining ticket. In ours, another member classifies the same class at essentially the same accuracy, 0.610 against 0.604, through on-target concepts such as \emph{endocarditis} and \emph{pericarditis}, so the audit ends with an immediate remedy: switch members, verified against the original model weights, with no retraining and no accuracy loss.

\begin{figure}[t]
    \centering
    \includegraphics[width=0.85\columnwidth]{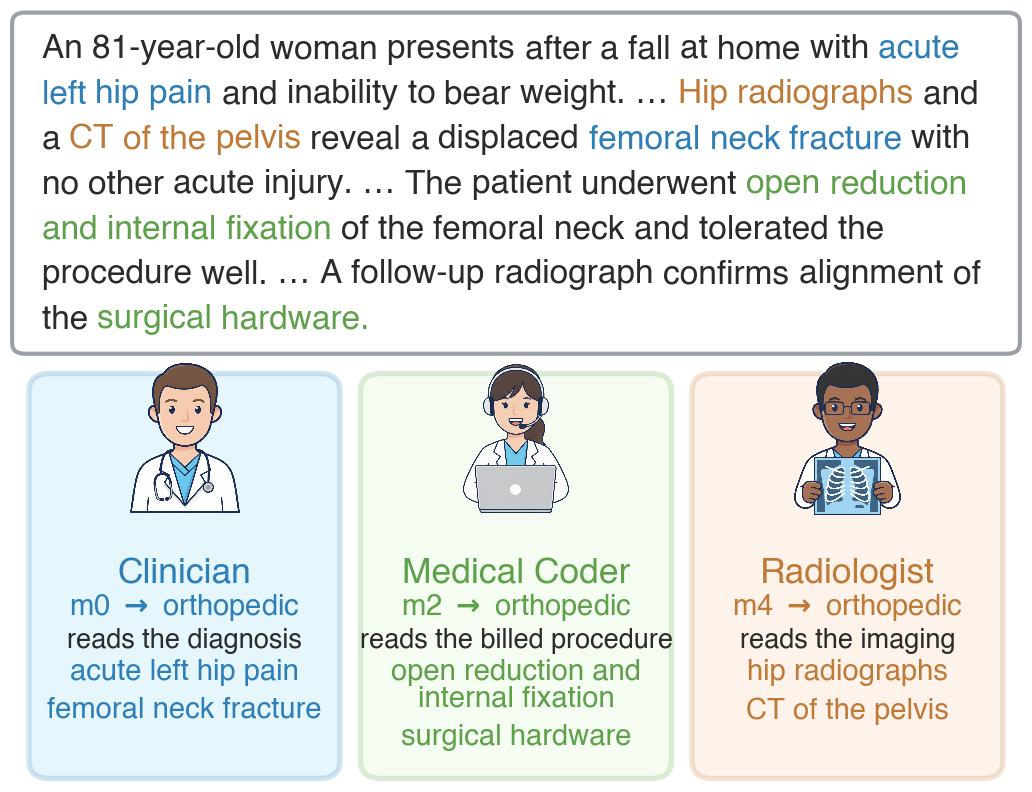}
    \caption{One decision, three legitimate readings. Three equally accurate members classify the same clinical case as orthopedic through disjoint concepts, the diagnosis, the billed procedure, and the imaging, and each professional role is served by the member whose rationale speaks its language.}
    \label{fig:stakeholder}
\end{figure}

\noindent\textbf{Instance and role level: one decision, several legitimate readings.} The multiplicity is visible on single predictions. On the clinical case in Figure~\ref{fig:stakeholder}, three members agree on \emph{orthopedic}, yet each reaches it through a disjoint block of concepts: one reads the diagnosis (\emph{acute left hip pain}, \emph{femoral neck fracture}), another the billed procedure (\emph{open reduction and internal fixation}, \emph{surgical hardware}), a third the imaging (\emph{hip radiographs}, \emph{CT of the pelvis}). All three readings are legitimate, and they map directly onto professional roles. We score a member's alignment to a role by the share of its importance weight on the role's preferred concept categories, and each role deploys its highest-scoring member: the clinician gets the diagnostic reading, the medical coder the procedural one, the radiologist the imaging one. The prediction is shared; the justification is the one each role would itself have written.

\section{Conclusion and Limitations}

Rationale multiplicity has mostly been observed rather than constructed. PluralCBM constructs and verifies it for text classification, aggregating a quality-validated concept pool from multiple LLMs and training Rashomon sets of CBMs with fully disjoint rationales at a small accuracy cost. Three limitations remain. First, statistically correlated yet semantically unrelated concepts can substitute for one another, so disjointness operates at the vocabulary level, not functional independence; perspective-stratified generation would close this gap. Second, we construct a Rashomon slice under design constraints~\citep{feng2025many}, not the full set. Third, all four tasks are public benchmarks, still at a distance from real deployment.

\clearpage
\linespread{1}\selectfont
\bibliography{aaai2027}

\begin{thebibliography}{59}
\providecommand{\natexlab}[1]{#1}

\bibitem[{Babbar et~al.(2026)Babbar, Boner, Seltzer, and Rudin}]{babbarfalling}
Babbar, V.; Boner, Z.; Seltzer, M.; and Rudin, C. 2026.
\newblock Falling Trees: A Model Class for Interpretable Risk Prioritization.
\newblock In \emph{Forty-third International Conference on Machine Learning}.

\bibitem[{Beck and Teboulle(2009)}]{beck2009fast}
Beck, A.; and Teboulle, M. 2009.
\newblock A Fast Iterative Shrinkage-Thresholding Algorithm for Linear Inverse
  Problems.
\newblock \emph{SIAM Journal on Imaging Sciences}, 2(1): 183--202.

\bibitem[{Black, Raghavan, and Barocas(2022)}]{black2022model}
Black, E.; Raghavan, M.; and Barocas, S. 2022.
\newblock Model Multiplicity: Opportunities, Concerns, and Solutions.
\newblock In \emph{Proceedings of the 2022 ACM Conference on Fairness,
  Accountability, and Transparency (FAccT)}, 850--863.

\bibitem[{Boyle(2019)}]{boyle2021medical}
Boyle, T. 2019.
\newblock Medical Transcriptions.
\newblock Kaggle.
  \url{https://www.kaggle.com/datasets/tboyle10/medicaltranscriptions}.
\newblock Accessed: 2026-07-16.

\bibitem[{Breiman(2001)}]{breiman2003statistical}
Breiman, L. 2001.
\newblock Statistical Modeling: The Two Cultures.
\newblock \emph{Statistical Science}, 16(3): 199--231.

\bibitem[{Campbell and Allen(2017)}]{campbell2017within}
Campbell, F.; and Allen, G.~I. 2017.
\newblock Within Group Variable Selection through the Exclusive Lasso.
\newblock \emph{Electronic Journal of Statistics}, 11(2): 4220--4257.

\bibitem[{(CFPB)(2023)}]{bureau2025consumer}
(CFPB), U. C. F. P.~B. 2023.
\newblock {U.S. Consumer Complaint Database}.
\newblock
  \url{https://www.consumerfinance.gov/data-research/consumer-complaints/}.
\newblock Accessed: 2026-07-16.

\bibitem[{D'Amour et~al.(2022)D'Amour, Heller, Moldovan, Adlam, Alipanahi,
  Beutel, Chen, Deaton, Eisenstein, Hoffman et~al.}]{d2022underspecification}
D'Amour, A.; Heller, K.; Moldovan, D.; Adlam, B.; Alipanahi, B.; Beutel, A.;
  Chen, C.; Deaton, J.; Eisenstein, J.; Hoffman, M.~D.; et~al. 2022.
\newblock Underspecification presents challenges for credibility in modern
  machine learning.
\newblock \emph{Journal of Machine Learning Research}, 23(226): 1--61.

\bibitem[{Devlin et~al.(2019)Devlin, Chang, Lee, and
  Toutanova}]{devlin2019bert}
Devlin, J.; Chang, M.-W.; Lee, K.; and Toutanova, K. 2019.
\newblock {BERT}: Pre-training of Deep Bidirectional Transformers for Language
  Understanding.
\newblock In \emph{Proceedings of the 2019 Conference of the North American
  Chapter of the Association for Computational Linguistics: Human Language
  Technologies (NAACL-HLT)}, 4171--4186.

\bibitem[{Dong and Rudin(2020)}]{dong2020exploring}
Dong, J.; and Rudin, C. 2020.
\newblock Exploring the cloud of variable importance for the set of all good
  models.
\newblock \emph{Nature Machine Intelligence}, 2(12): 810--824.

\bibitem[{Donnelly et~al.(2025)Donnelly, Guo, Barnett, McTavish, Chen, and
  Rudin}]{donnelly2025rashomon}
Donnelly, J.; Guo, Z.; Barnett, A.~J.; McTavish, H.; Chen, C.; and Rudin, C.
  2025.
\newblock Rashomon Sets for Prototypical-Part Networks: Editing Interpretable
  Models in Real-Time.
\newblock In \emph{Proceedings of the IEEE/CVF Conference on Computer Vision
  and Pattern Recognition (CVPR)}, 4528--4538.

\bibitem[{Donnelly et~al.(2023)Donnelly, Katta, Rudin, and
  Browne}]{donnelly2023rashomon}
Donnelly, J.; Katta, S.; Rudin, C.; and Browne, E. 2023.
\newblock The rashomon importance distribution: Getting rid of unstable, single
  model-based variable importance.
\newblock \emph{Advances in Neural Information Processing Systems}, 36:
  6267--6279.

\bibitem[{Eerlings et~al.(2026)Eerlings, Zoomers, Liesenborgs, Ruiz, and
  Luyten}]{eerlings2026diverse}
Eerlings, G.; Zoomers, B.; Liesenborgs, J.; Ruiz, G.~R.; and Luyten, K. 2026.
\newblock DIVERSE: Disagreement-Inducing Vector Evolution for Rashomon Set
  Exploration.
\newblock In \emph{International Conference on Learning Representations}.

\bibitem[{Feng et~al.(2026)Feng, Zhang, Xi, Hsu, Semenova, and
  Zhong}]{feng2025many}
Feng, S.; Zhang, C.; Xi, M.; Hsu, E.; Semenova, L.; and Zhong, C. 2026.
\newblock Parameter-Efficient Construction of the {Rashomon} Slice for Concept
  Bottleneck Models.
\newblock \emph{Transactions on Machine Learning Research}.

\bibitem[{Fisher, Rudin, and Dominici(2019)}]{fisher2019all}
Fisher, A.; Rudin, C.; and Dominici, F. 2019.
\newblock All Models are Wrong, but Many are Useful: Learning a Variable's
  Importance by Studying an Entire Class of Prediction Models Simultaneously.
\newblock \emph{Journal of Machine Learning Research}, 20(177): 1--81.

\bibitem[{Gao, Yao, and Chen(2021)}]{gao2021simcse}
Gao, T.; Yao, X.; and Chen, D. 2021.
\newblock {SimCSE}: Simple Contrastive Learning of Sentence Embeddings.
\newblock In \emph{Proceedings of the 2021 Conference on Empirical Methods in
  Natural Language Processing (EMNLP)}, 6894--6910.

\bibitem[{Hsu et~al.(2026)Hsu, Cao, Semenova, and Zhong}]{hsu2026rashomon}
Hsu, E.; Cao, T.; Semenova, L.; and Zhong, C. 2026.
\newblock The rashomon set has it all: Analyzing trustworthiness of trees under
  multiplicity.
\newblock \emph{Advances in Neural Information Processing Systems}, 38.

\bibitem[{Hsu and Calmon(2022)}]{hsu2022rashomon}
Hsu, H.; and Calmon, F. 2022.
\newblock Rashomon capacity: A metric for predictive multiplicity in
  classification.
\newblock \emph{Advances in Neural Information Processing Systems}, 35:
  28988--29000.

\bibitem[{Hsu et~al.(2024)Hsu, Li, Hu, and Chen}]{hsu2024dropout}
Hsu, H.; Li, G.; Hu, S.; and Chen, C.-F. 2024.
\newblock Dropout-Based {Rashomon} Set Exploration for Efficient Predictive
  Multiplicity Estimation.
\newblock In \emph{International Conference on Learning Representations
  (ICLR)}.

\bibitem[{Hu et~al.(2022)Hu, Shen, Wallis, Allen-Zhu, Li, Wang, Wang, and
  Chen}]{hu2022lora}
Hu, E.~J.; Shen, Y.; Wallis, P.; Allen-Zhu, Z.; Li, Y.; Wang, S.; Wang, L.; and
  Chen, W. 2022.
\newblock {LoRA}: Low-Rank Adaptation of Large Language Models.
\newblock In \emph{International Conference on Learning Representations
  (ICLR)}.

\bibitem[{Huang et~al.(2024)Huang, Song, Hu, Zhang, Wang, and
  Song}]{huang2024concept}
Huang, Q.; Song, J.; Hu, J.; Zhang, H.; Wang, Y.; and Song, M. 2024.
\newblock On the Concept Trustworthiness in Concept Bottleneck Models.
\newblock In \emph{Proceedings of the AAAI Conference on Artificial
  Intelligence}, volume~38, 21161--21168.

\bibitem[{Kim et~al.(2023)Kim, Jung, Park, Kim, and
  Yoon}]{kim2023probabilistic}
Kim, E.; Jung, D.; Park, S.; Kim, S.; and Yoon, S. 2023.
\newblock Probabilistic Concept Bottleneck Models.
\newblock In \emph{International Conference on Machine Learning}, 16521--16540.
  PMLR.

\bibitem[{Koh et~al.(2020)Koh, Nguyen, Tang, Mussmann, Pierson, Kim, and
  Liang}]{koh2020concept}
Koh, P.~W.; Nguyen, T.; Tang, Y.~S.; Mussmann, S.; Pierson, E.; Kim, B.; and
  Liang, P. 2020.
\newblock Concept Bottleneck Models.
\newblock In \emph{International Conference on Machine Learning (ICML)},
  5338--5348. PMLR.

\bibitem[{Lakshminarayanan, Pritzel, and
  Blundell(2017)}]{lakshminarayanan2017simple}
Lakshminarayanan, B.; Pritzel, A.; and Blundell, C. 2017.
\newblock Simple and scalable predictive uncertainty estimation using deep
  ensembles.
\newblock \emph{Advances in neural information processing systems}, 30.

\bibitem[{Langlade et~al.(2025)Langlade, Ferry, Laberge, and
  Vidal}]{langlade2025fairness}
Langlade, L.; Ferry, J.; Laberge, G.; and Vidal, T. 2025.
\newblock Fairness and Sparsity Within Rashomon Sets: Enumeration-Free
  Exploration and Characterization.
\newblock In \emph{Proceedings of the AAAI/ACM Conference on AI, Ethics, and
  Society}, volume~8, 1536--1547.

\bibitem[{Lee, Yao, and Finn(2023)}]{lee2022diversify}
Lee, Y.; Yao, H.; and Finn, C. 2023.
\newblock Diversify and Disambiguate: Out-of-Distribution Robustness via
  Disagreement.
\newblock In \emph{International Conference on Learning Representations
  (ICLR)}.

\bibitem[{Li, Barnard, and Deng(2026)}]{lipractical}
Li, S.; Barnard, A.~S.; and Deng, Q. 2026.
\newblock Practical and Efficient Rashomon Set Sampling for Model
  Interpretability.
\newblock In \emph{The 29th International Conference on Artificial Intelligence
  and Statistics}.

\bibitem[{Li et~al.(2024{\natexlab{a}})Li, Liu, Deng, and
  Barnard}]{li2024exagree}
Li, S.; Liu, T.; Deng, Q.; and Barnard, A.~S. 2024{\natexlab{a}}.
\newblock EXAGREE: Mitigating Explanation Disagreement with Stakeholder-Aligned
  Models.
\newblock \emph{arXiv preprint arXiv:2411.01956}.

\bibitem[{Li et~al.(2024{\natexlab{b}})Li, Wang, Deng, and
  Barnard}]{li2024exploring}
Li, S.; Wang, R.; Deng, Q.; and Barnard, A. 2024{\natexlab{b}}.
\newblock Exploring the cloud of feature interaction scores in a Rashomon set.
\newblock In \emph{International Conference on Learning Representations},
  volume 2024, 27322--27344.

\bibitem[{Liu et~al.(2019)Liu, Ott, Goyal, Du, Joshi, Chen, Levy, Lewis,
  Zettlemoyer, and Stoyanov}]{liu2019roberta}
Liu, Y.; Ott, M.; Goyal, N.; Du, J.; Joshi, M.; Chen, D.; Levy, O.; Lewis, M.;
  Zettlemoyer, L.; and Stoyanov, V. 2019.
\newblock {RoBERTa}: A Robustly Optimized {BERT} Pretraining Approach.
\newblock arXiv:1907.11692.

\bibitem[{Ludan et~al.(2023)Ludan, Lyu, Yang, Dugan, Yatskar, and
  Callison-Burch}]{ludan2023interpretable}
Ludan, J.~M.; Lyu, Q.; Yang, Y.; Dugan, L.; Yatskar, M.; and Callison-Burch, C.
  2023.
\newblock Interpretable-by-Design Text Understanding with Iteratively Generated
  Concept Bottleneck.
\newblock arXiv:2310.19660.

\bibitem[{Manakul, Liusie, and Gales(2023)}]{manakul2023selfcheckgpt}
Manakul, P.; Liusie, A.; and Gales, M. 2023.
\newblock {SelfCheckGPT}: Zero-Resource Black-Box Hallucination Detection for
  Generative Large Language Models.
\newblock In \emph{Proceedings of the 2023 Conference on Empirical Methods in
  Natural Language Processing (EMNLP)}, 9004--9017. Association for
  Computational Linguistics.

\bibitem[{Margeloiu et~al.(2021)Margeloiu, Ashman, Bhatt, Chen, Jamnik, and
  Weller}]{margeloiu2021concept}
Margeloiu, A.; Ashman, M.; Bhatt, U.; Chen, Y.; Jamnik, M.; and Weller, A.
  2021.
\newblock Do Concept Bottleneck Models Learn as Intended?
\newblock In \emph{ICLR 2021 Workshop on Responsible AI}.

\bibitem[{Marx, Calmon, and Ustun(2020)}]{marx2020predictive}
Marx, C.; Calmon, F.; and Ustun, B. 2020.
\newblock Predictive Multiplicity in Classification.
\newblock In \emph{International Conference on Machine Learning (ICML)},
  6765--6774. PMLR.

\bibitem[{Mathew et~al.(2021)Mathew, Saha, Yimam, Biemann, Goyal, and
  Mukherjee}]{mathew2021hatexplain}
Mathew, B.; Saha, P.; Yimam, S.~M.; Biemann, C.; Goyal, P.; and Mukherjee, A.
  2021.
\newblock {HateXplain}: A Benchmark Dataset for Explainable Hate Speech
  Detection.
\newblock In \emph{Proceedings of the AAAI Conference on Artificial
  Intelligence}, volume~35, 14867--14875.

\bibitem[{Molero-R{\'\i}o et~al.(2026)Molero-R{\'\i}o, Li, Wang, and
  Rudin}]{molero2026fast}
Molero-R{\'\i}o, C.; Li, B.; Wang, T.; and Rudin, C. 2026.
\newblock Fast Rashomon Sets of Sparse Rule Sets.
\newblock \emph{Machine Learning}, 115(7): 165.

\bibitem[{Oikarinen et~al.(2023)Oikarinen, Das, Nguyen, and
  Weng}]{oikarinen2023label}
Oikarinen, T.; Das, S.; Nguyen, L.~M.; and Weng, T.-W. 2023.
\newblock Label-Free Concept Bottleneck Models.
\newblock In \emph{International Conference on Learning Representations
  (ICLR)}.

\bibitem[{Parikh and Boyd(2014)}]{parikh2014proximal}
Parikh, N.; and Boyd, S. 2014.
\newblock Proximal Algorithms.
\newblock \emph{Foundations and Trends in Optimization}, 1(3): 127--239.

\bibitem[{Reimers and Gurevych(2019)}]{reimers2019sentence}
Reimers, N.; and Gurevych, I. 2019.
\newblock {Sentence-BERT}: Sentence Embeddings using {Siamese} {BERT}-Networks.
\newblock In \emph{Proceedings of the 2019 Conference on Empirical Methods in
  Natural Language Processing and the 9th International Joint Conference on
  Natural Language Processing (EMNLP-IJCNLP)}, 3982--3992.

\bibitem[{Rudin(2019)}]{rudin2019stop}
Rudin, C. 2019.
\newblock Stop Explaining Black Box Machine Learning Models for High Stakes
  Decisions and Use Interpretable Models Instead.
\newblock \emph{Nature Machine Intelligence}, 1(5): 206--215.

\bibitem[{Rudin et~al.(2024)Rudin, Zhong, Semenova, Seltzer, Parr, Liu, Katta,
  Donnelly, Chen, and Boner}]{rudin2024position}
Rudin, C.; Zhong, C.; Semenova, L.; Seltzer, M.; Parr, R.; Liu, J.; Katta, S.;
  Donnelly, J.; Chen, H.; and Boner, Z. 2024.
\newblock Position: Amazing Things Come From Having Many Good Models.
\newblock In \emph{International Conference on Machine Learning}, 42783--42795.
  PMLR.

\bibitem[{Sanh et~al.(2019)Sanh, Debut, Chaumond, and
  Wolf}]{sanh2019distilbert}
Sanh, V.; Debut, L.; Chaumond, J.; and Wolf, T. 2019.
\newblock {DistilBERT}, a Distilled Version of {BERT}: Smaller, Faster, Cheaper
  and Lighter.
\newblock arXiv:1910.01108.

\bibitem[{Schopf, Braun, and Matthes(2022)}]{schopf2022evaluating}
Schopf, T.; Braun, D.; and Matthes, F. 2022.
\newblock Evaluating Unsupervised Text Classification: Zero-Shot and
  Similarity-Based Approaches.
\newblock In \emph{Proceedings of the 2022 6th International Conference on
  Natural Language Processing and Information Retrieval (NLPIR)}, 6--15.

\bibitem[{Semenova et~al.(2023)Semenova, Chen, Parr, and
  Rudin}]{semenova2023path}
Semenova, L.; Chen, H.; Parr, R.; and Rudin, C. 2023.
\newblock A path to simpler models starts with noise.
\newblock \emph{Advances in neural information processing systems}, 36:
  3362--3401.

\bibitem[{Semenova, Rudin, and Parr(2022)}]{semenova2022existence}
Semenova, L.; Rudin, C.; and Parr, R. 2022.
\newblock On the existence of simpler machine learning models.
\newblock In \emph{Proceedings of the 2022 ACM Conference on Fairness,
  Accountability, and Transparency}, 1827--1858.

\bibitem[{Socher et~al.(2013)Socher, Perelygin, Wu, Chuang, Manning, Ng, and
  Potts}]{socher2013recursive}
Socher, R.; Perelygin, A.; Wu, J.; Chuang, J.; Manning, C.~D.; Ng, A.~Y.; and
  Potts, C. 2013.
\newblock Recursive Deep Models for Semantic Compositionality over a Sentiment
  Treebank.
\newblock In \emph{Proceedings of the 2013 Conference on Empirical Methods in
  Natural Language Processing (EMNLP)}, 1631--1642.

\bibitem[{Song et~al.(2020)Song, Tan, Qin, Lu, and Liu}]{song2020mpnet}
Song, K.; Tan, X.; Qin, T.; Lu, J.; and Liu, T.-Y. 2020.
\newblock {MPNet}: Masked and Permuted Pre-training for Language Understanding.
\newblock In \emph{Advances in Neural Information Processing Systems},
  volume~33, 16857--16867.

\bibitem[{Sun et~al.(2025)Sun, Oikarinen, Ustun, and Weng}]{sun2025concept}
Sun, C.-E.; Oikarinen, T.; Ustun, B.; and Weng, T.-W. 2025.
\newblock Concept Bottleneck Large Language Models.
\newblock In \emph{International Conference on Learning Representations
  (ICLR)}.

\bibitem[{Turbal, Voitsitska, and Semenova(2026)}]{turbal2026ellice}
Turbal, B.; Voitsitska, I.; and Semenova, L. 2026.
\newblock ElliCE: Efficient and provably robust algorithmic recourse via the
  rashomon sets.
\newblock \emph{Advances in Neural Information Processing Systems}, 38:
  123872--123893.

\bibitem[{Vandenhirtz et~al.(2024)Vandenhirtz, Laguna, Marcinkevi{\v{c}}s, and
  Vogt}]{vandenhirtz2024stochastic}
Vandenhirtz, M.; Laguna, S.; Marcinkevi{\v{c}}s, R.; and Vogt, J.~E. 2024.
\newblock Stochastic concept bottleneck models.
\newblock \emph{Advances in Neural Information Processing Systems}, 37:
  51787--51810.

\bibitem[{Wang et~al.(2023)Wang, Wei, Schuurmans, Le, Chi, Narang, Chowdhery,
  and Zhou}]{wang2023selfconsistency}
Wang, X.; Wei, J.; Schuurmans, D.; Le, Q.; Chi, E.; Narang, S.; Chowdhery, A.;
  and Zhou, D. 2023.
\newblock Self-Consistency Improves Chain of Thought Reasoning in Language
  Models.
\newblock In \emph{International Conference on Learning Representations
  (ICLR)}.

\bibitem[{Watson-Daniels, Parkes, and Ustun(2023)}]{watson2023predictive}
Watson-Daniels, J.; Parkes, D.~C.; and Ustun, B. 2023.
\newblock Predictive multiplicity in probabilistic classification.
\newblock In \emph{Proceedings of the AAAI Conference on Artificial
  Intelligence}, volume~37, 10306--10314.

\bibitem[{Xin et~al.(2022)Xin, Zhong, Chen, Takagi, Seltzer, and
  Rudin}]{xin2022exploring}
Xin, R.; Zhong, C.; Chen, Z.; Takagi, T.; Seltzer, M.; and Rudin, C. 2022.
\newblock Exploring the Whole {Rashomon} Set of Sparse Decision Trees.
\newblock In \emph{Advances in Neural Information Processing Systems},
  volume~35, 14071--14084.

\bibitem[{Xu et~al.(2024)Xu, Qin, Mi, Wang, and Li}]{xu2024energy}
Xu, X.; Qin, Y.; Mi, L.; Wang, H.; and Li, X. 2024.
\newblock ENERGY-BASED CONCEPT BOTTLENECK MODELS: UNIFYING PREDICTION, CONCEPT
  INTERVENTION, AND PROBABILISTIC INTERPRETATIONS.
\newblock In \emph{12th International Conference on Learning Representations,
  ICLR 2024}.

\bibitem[{Yang et~al.(2023)Yang, Panagopoulou, Zhou, Jin, Callison-Burch, and
  Yatskar}]{yang2023language}
Yang, Y.; Panagopoulou, A.; Zhou, S.; Jin, D.; Callison-Burch, C.; and Yatskar,
  M. 2023.
\newblock Language in a Bottle: Language Model Guided Concept Bottlenecks for
  Interpretable Image Classification.
\newblock In \emph{Proceedings of the IEEE/CVF Conference on Computer Vision
  and Pattern Recognition (CVPR)}, 19187--19197.

\bibitem[{Zarlenga et~al.(2022)Zarlenga, Barbiero, Ciravegna, Marra, Giannini,
  Diligenti, Shams, Precioso, Melacci, Weller, Li{\'{o}}, and
  Jamnik}]{espinosa2022concept}
Zarlenga, M.~E.; Barbiero, P.; Ciravegna, G.; Marra, G.; Giannini, F.;
  Diligenti, M.; Shams, Z.; Precioso, F.; Melacci, S.; Weller, A.; Li{\'{o}},
  P.; and Jamnik, M. 2022.
\newblock Concept Embedding Models: Beyond the Accuracy-Explainability
  Trade-Off.
\newblock In Koyejo, S.; Mohamed, S.; Agarwal, A.; Belgrave, D.; Cho, K.; and
  Oh, A., eds., \emph{Advances in Neural Information Processing Systems 35:
  Annual Conference on Neural Information Processing Systems 2022, NeurIPS
  2022, New Orleans, LA, USA, November 28 - December 9, 2022}.

\bibitem[{Zhang, Zhao, and LeCun(2015)}]{zhang2015character}
Zhang, X.; Zhao, J.; and LeCun, Y. 2015.
\newblock Character-level Convolutional Networks for Text Classification.
\newblock In \emph{Advances in Neural Information Processing Systems},
  649--657.

\bibitem[{Zhong et~al.(2023)Zhong, Chen, Liu, Seltzer, and
  Rudin}]{zhong2023exploring}
Zhong, C.; Chen, Z.; Liu, J.; Seltzer, M.; and Rudin, C. 2023.
\newblock Exploring and Interacting with the Set of Good Sparse Generalized
  Additive Models.
\newblock In \emph{Advances in Neural Information Processing Systems},
  volume~36, 56673--56699.

\bibitem[{Zhou, Jin, and Hoi(2010)}]{zhou2010exclusive}
Zhou, Y.; Jin, R.; and Hoi, S. C.~H. 2010.
\newblock Exclusive Lasso for Multi-task Feature Selection.
\newblock In \emph{Proceedings of the Thirteenth International Conference on
  Artificial Intelligence and Statistics (AISTATS)}, volume~9, 988--995.

\end{thebibliography}
\twocolumn[\begin{center}{\LARGE\bfseries Supplementary Material}\end{center}\vspace{8pt}]
\captionsetup{font=small,skip=4pt}
\setlength{\textfloatsep}{9pt plus 2pt minus 2pt}
\setlength{\floatsep}{7pt plus 2pt minus 2pt}
\setlength{\intextsep}{8pt plus 2pt minus 2pt}
\setcounter{secnumdepth}{1}
\setcounter{section}{0}
\renewcommand{\thesection}{\Alph{section}}
\setcounter{table}{0}
\renewcommand{\thetable}{S\arabic{table}}
\setcounter{figure}{0}
\renewcommand{\thefigure}{S\arabic{figure}}
This supplement gives implementation details (Section A), the concept-pool construction and audit (B), mechanism ablations (C), the semantic-distinctness protocol and a concept-intervention test (D), robustness across backbones (E), governance details (F), and the prompt templates (G). All disjointness numbers use the deployment checkpoints, taken at the final epoch after full sparsification, and they match the main table.

\FloatBarrier
\section{Implementation and Reproducibility}

\paragraph{Computing infrastructure.} All experiments run on a single NVIDIA A100-SXM4-40GB with driver 550.127.05 and CUDA runtime 12.1, an 8-core CPU, and 15\,GiB of system memory, under Ubuntu 22.04.3 with kernel 6.2.0. The software stack is Python 3.10.12, PyTorch 2.5.1 built for CUDA 12.1, Transformers 4.44.2, PEFT 0.13.2, sentence-transformers 5.6.0, and NumPy 2.2.6.

\paragraph{Training configuration.} Table~\ref{tab:hyper} lists the full configuration. The encoder is a frozen \texttt{roberta-base} shared by all members; each member adds its own LoRA adapter, concept head, and sparse classifier head.

\begin{table}[!htb]
\centering
\small
\begin{tabular}{@{}p{2.6cm}p{5.0cm}@{}}
\toprule
Component & Setting \\
\midrule
Shared encoder & \texttt{roberta-base}, frozen, $d{=}768$ \\
Per-member LoRA & rank $8$, $\alpha{=}16$, dropout $0.1$; on query/key/value and attention-output projections of every layer \\
Concept head & linear $W_m \in \mathbb{R}^{J \times 768}$ \\
Classifier head & linear $V_m \in \mathbb{R}^{K \times J}$ \\
Concept loss & negative cubic cosine similarity \\
Diversity weight $\alpha$ & dynamic in $[0.9,1.0]$ by gradient magnitude \\
Sparsity $\tau$ ($L_1$) & $0.02$ (Medical, CFPB: $0.010$) \\
$\lambda$ & $1.0$ \\
Epochs / prox cadence & $8$ / per epoch (first two warm up) \\
$M$ & $3$ (robustness: $5,7,10,15,20,30$) \\
\bottomrule
\end{tabular}
\caption{Training hyperparameters and protocol.}
\label{tab:hyper}
\end{table}

\paragraph{Seeds.} Every run seeds \texttt{torch}, \texttt{numpy}, and the data order from a single integer; member $m$ additionally offsets its initialization by $m$. The main table averages seeds $0,1,2$.

\paragraph{Compute cost.} The frozen \texttt{roberta-base} backbone, about $125$M parameters, is shared by all members and never updated, so it is paid once regardless of $M$. Each member adds only about one million trainable parameters (Table~\ref{tab:cost}), so even $M{=}30$ trains an order of magnitude below the backbone size, and a single CBM, the black box, and one member differ little. Peak GPU memory is $7.1$\,GiB at $M{=}1$ and $17.2$\,GiB at $M{=}3$ on CFPB, well within one $40$\,GB card. Wall-clock grows roughly linearly with $M$ because each member needs its own forward pass through the shared encoder, but the encoder is loaded once and its gradients are never computed, so $M$ members cost far less than $M$ independently fine-tuned CBMs.

\begin{table}[!htb]
\centering
\small
\setlength{\tabcolsep}{2.6pt}
\begin{tabular}{@{}lccccc@{}}
\toprule
 & black box & $M{=}1$ & $M{=}3$ & $M{=}5$ & $M{=}30$ \\
\midrule
Trainable params (M) & 0.59 & 0.94 & 2.82 & 4.70 & 28.2 \\
\bottomrule
\end{tabular}
\caption{Trainable parameters on CFPB (pool $P{=}453$), excluding the shared frozen $125$M backbone. Each member adds about one million parameters.}
\label{tab:cost}
\end{table}

\FloatBarrier
\section{Concept Pool Construction and Audit}

\paragraph{Generation settings.} We query every LLM through OpenRouter at temperature $0.7$ with ten fixed seeds ($11, 22, \ldots, 99, 100$). Each call requests a fixed number of concepts per class, $100$ on SST-2 and $50$ on AGNews, and we issue up to five follow-up requests when a response falls short. The eleven LLMs are six instruction-tuned models (GPT-4.1, Claude Sonnet 4.5, Llama-3.3-70B-Instruct, Mistral Large 2512, Qwen-2.5-72B-Instruct, DeepSeek-V3) and five reasoning models (Gemini 2.5 Pro, o4-mini, DeepSeek-R1, Qwen3-235B-A22B-Thinking-2507, Kimi-K2-Thinking). The SST-2, AGNews, and Medical pools use all eleven. The MTSamples pool uses Claude Sonnet 4.5, Llama-3.3-70B-Instruct, Mistral Large 2512, GPT-4.1, and o4-mini with ten seeds each, plus Gemini 2.5 Pro with two seeds.

\paragraph{Clustering in Gates 1 and 2.} \texttt{all-mpnet-base-v2} is a Sentence-Transformers encoder that maps a short text to a $768$-dimensional embedding (Song et al.\ 2020; Reimers and Gurevych 2019). Agglomerative clustering starts with every concept as its own cluster and repeatedly merges the two closest clusters, stopping once their average cosine distance exceeds $0.30$. Gate 1 applies the idea of self-consistency (Wang et al.\ 2023) to concept lists: each LLM is sampled ten times, and a cluster survives only if at least five seeds produce it. This filter stays within one LLM's view, so we also aggregate across LLMs, and about half of the concept clusters come from a single LLM (main text, Q1).

\paragraph{Concept-generation prompt.} We generate concepts with the concept-generation prompt of CB-LLM (Sun et al.\ 2025), used verbatim, so the generating LLM is the only variable. The template for one SST-2 class is shown in Listing~\ref{lst:gen}; each class uses the same template with its own four in-context examples.

\paragraph{Three-gate funnel.} Table~\ref{tab:funnel} traces candidates through within-model stability, cross-model deduplication, and data grounding.

\begin{table}[!htb]
\centering
\small
\begin{tabular}{@{}lccccc@{}}
\toprule
Class & raw & clusters & gate 1 & gate 2 & \textbf{gate 3} \\
\midrule
\multicolumn{6}{@{}l}{\textit{AGNews} ($22{,}000 \rightarrow 568$)} \\
world & 5{,}500 & 1{,}802 & 404 & 137 & \textbf{130} \\
sports & 5{,}500 & 1{,}770 & 405 & 129 & \textbf{122} \\
business & 5{,}500 & 1{,}729 & 430 & 193 & \textbf{183} \\
technology & 5{,}500 & 2{,}177 & 324 & 140 & \textbf{133} \\
\midrule
\multicolumn{6}{@{}l}{\textit{SST-2} ($22{,}000 \rightarrow 390$)} \\
negative & 11{,}000 & 3{,}214 & 703 & 206 & \textbf{195} \\
positive & 11{,}000 & 3{,}173 & 754 & 206 & \textbf{195} \\
\bottomrule
\end{tabular}
\caption{Concept-pool funnel. Gate 1 keeps clusters covered by $\geq 5$ of $10$ seeds; gate 2 deduplicates across LLMs; gate 3 drops ungroundable concepts.}
\label{tab:funnel}
\end{table}

\paragraph{Pool sizes for the high-stakes tasks.} The pools hold $604$ concepts over $5$ classes for Medical, $453$ over $5$ for CFPB, $616$ over $5$ for MTSamples, and $294$ over $3$ for HateXplain. These match the pool sizes $P$ used throughout.

\paragraph{Generation multiplicity.} On SST-2 the $22{,}000$ raw concepts deduplicate to $2{,}575$ cross-model clusters. Only $191$ are core, covered by at least $9$ of $11$ LLMs, while $1{,}697$ are fringe, proposed by at most $2$ LLMs, so about two thirds of the vocabulary is proposed by one or two models alone.

\paragraph{Provenance of the AGNews pool.} Each concept in the final pool records the LLMs whose stable concepts fall into its cross-LLM cluster. Table~\ref{tab:prov} counts them for the $568$ AGNews concepts. Exactly one LLM proposes $276$ concepts ($48.6\%$), two LLMs propose $105$, and all eleven propose only $6$. The largest single share is $31.2\%$, so any one LLM would supply less than a third of this vocabulary.

\begin{table}[!htb]
\centering
\small
\begin{tabular}{@{}lcc@{}}
\toprule
LLM & Concepts & Share \\
\midrule
Claude Sonnet 4.5 & 177 & 31.2\% \\
DeepSeek-V3 & 166 & 29.2\% \\
Mistral Large 2512 & 149 & 26.2\% \\
DeepSeek-R1 & 148 & 26.1\% \\
Gemini 2.5 Pro & 145 & 25.5\% \\
GPT-4.1 & 139 & 24.5\% \\
Qwen-2.5-72B-Instruct & 137 & 24.1\% \\
Llama-3.3-70B-Instruct & 127 & 22.4\% \\
Qwen3-235B-A22B-Thinking & 115 & 20.2\% \\
o4-mini & 101 & 17.8\% \\
Kimi-K2-Thinking & 88 & 15.5\% \\
\bottomrule
\end{tabular}
\caption{Concepts in the final AGNews pool that each LLM proposes. A concept can have several proposing LLMs, so the shares sum to more than $100\%$.}
\label{tab:prov}
\end{table}

\paragraph{Pool quality.} A data-driven scan finds no concept whose single-concept label AUC exceeds $0.90$ on SST-2 and only two on AGNews, and label-paraphrase similarity stays low (Table~\ref{tab:audit}). Three out-of-pool LLM judges rate leakage at $1.37$ on SST-2 and $1.26$ on AGNews out of $5$, with clarity above $4.8$.

\begin{table}[!htb]
\centering
\small
\begin{tabular}{@{}lcc@{}}
\toprule
 & SST-2 (390) & AGNews (568) \\
\midrule
mean single-concept AUC & 0.626 & 0.699 \\
90th-percentile AUC & 0.712 & 0.835 \\
concepts with AUC $>0.90$ & 0 & 2 \\
judge leakage (1=none) & 1.37 & 1.26 \\
judge clarity & 4.87 & 4.83 \\
\bottomrule
\end{tabular}
\caption{Concept-pool quality audit.}
\label{tab:audit}
\end{table}

\begin{figure}[!htb]
\centering
\includegraphics[width=\columnwidth]{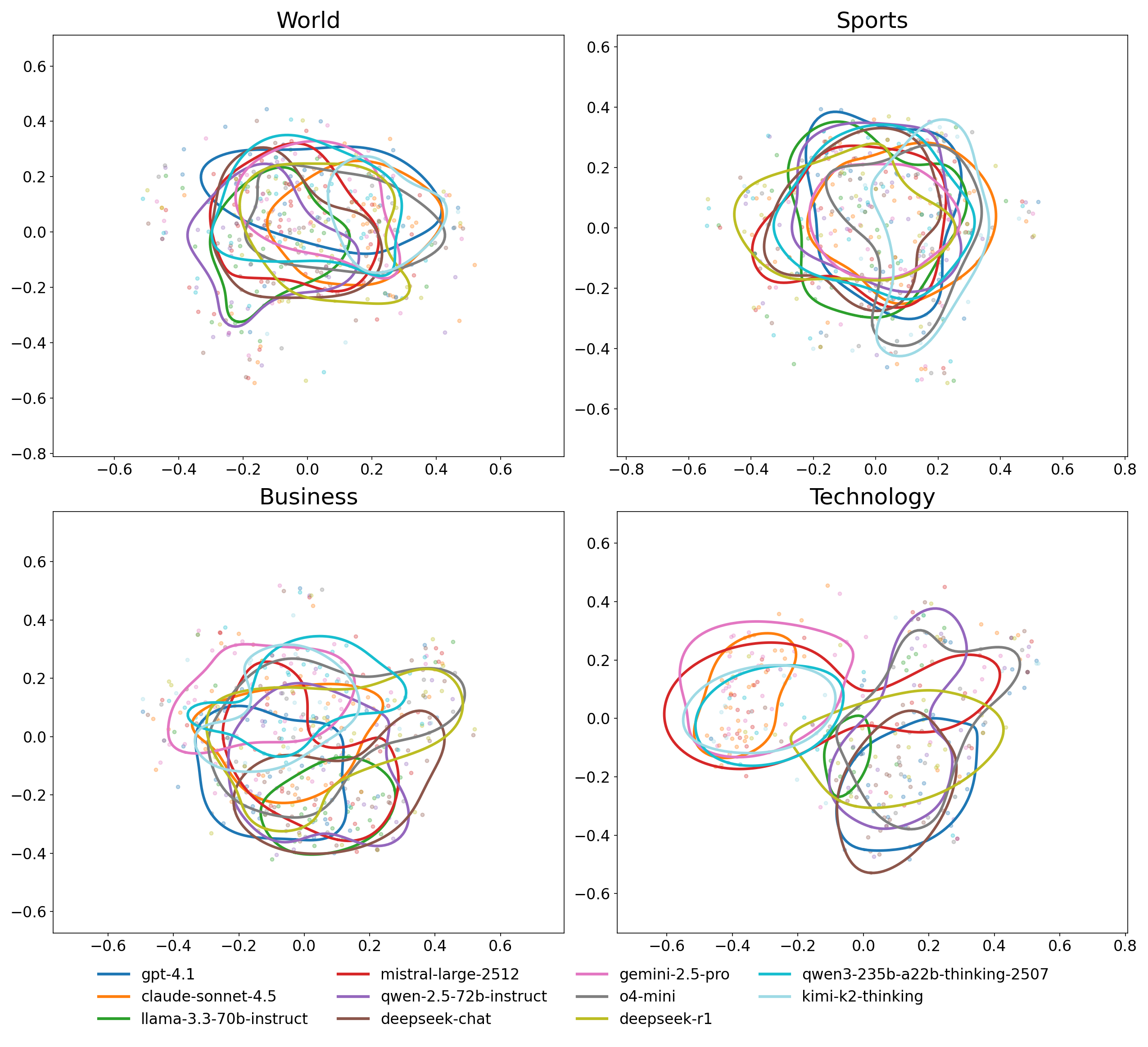}
\caption{Concept-space coverage of all eleven LLM vocabularies on the four AGNews classes. Each LLM occupies a systematically different region, so aggregating them widens the pool.}
\label{fig:cov11}
\end{figure}

\paragraph{Concept-quality judge prompt.} The three out-of-pool judges each receive the prompt in Listing~\ref{lst:quality}, with \texttt{\{task\}}, \texttt{\{cls\}}, and \texttt{\{items\}} substituted at run time.

\FloatBarrier
\section{Method Mechanism}

\paragraph{The importance metric is not scale-contaminated.} Concept activation scales are tightly matched, at a coefficient of variation of $0.17$, and the raw $|W|$ importance ranks almost identically to a scale-normalized version, at Spearman $0.986 \pm 0.005$. Ranking by raw importance and by activation-weighted importance therefore agree.

\paragraph{Disjointness is not only a small-support artifact.} After aligning members to equal top-$k$ support sizes on AGNews at $M{=}5$, our method stays at $D_{\mathrm{support}} \approx 1.0$ across $k \in \{40,60,80\}$ and three seeds, while the $\alpha{=}0$ control sits at $0.91$--$0.97$. The which-concept separation is real. The sparsity term opens room, and the diversity term fills it disjointly.

\paragraph{Capacity is not the limit.} Removing the concept bottleneck, a LoRA black box matches a fully fine-tuned black box within $1.3$ points on every task (Table~\ref{tab:capacity}), so the interpretability cost does not come from limited adapter capacity.

\begin{table}[!htb]
\centering
\small
\begin{tabular}{@{}lccc@{}}
\toprule
Task & LoRA black box & full fine-tune & $\Delta$ \\
\midrule
Medical & $.633 \pm .003$ & $.634 \pm .002$ & $-0.1$ \\
CFPB & $.848 \pm .002$ & $.853 \pm .001$ & $-0.5$ \\
MTSamples & $.908 \pm .018$ & $.895 \pm .010$ & $+1.3$ \\
HateXplain & $.690 \pm .005$ & $.699$ & $-0.9$ \\
\bottomrule
\end{tabular}
\caption{LoRA black box vs.\ full fine-tuning (5 seeds). Differences are at most $1.3$ points.}
\label{tab:capacity}
\end{table}

\paragraph{Input-side diversity is a second, orthogonal lever.} Giving each member its own concept scorer lowers the concept-reading cosine from $0.69$ to $0.59$ at $\alpha{=}0$ on AGNews while barely moving $D_{\mathrm{support}}$, whereas the importance term moves $D_{\mathrm{support}}$ without changing the reading cosine. Adding a bootstrap on top gives the lowest reading cosine, $0.46$ and $0.37$ across two seeds. Accuracy stays inside the $\epsilon$ band throughout.

\paragraph{Head versus library: additional detail.} The nested $g$/$h$ decomposition and its main findings appear in the main text. One additional observation: the task-dependent flip on the concept-identity channel (head-dominant on SST-2, library-dominant on AGNews) disappears once our method sparsifies both libraries' heads to zero sharing, where $g$'s share drops to about 1\%. The flip is therefore partly an overlap artifact of dense natural heads and partly a genuine cross-LLM vocabulary divergence. Note also that the decomposition $g = \mathrm{total} - h$ is approximate, since these distances need not decompose additively.

\FloatBarrier
\section{The Disjointness Is Genuine}

Our supports do not just beat a random floor by a small margin. They share \emph{exactly zero} concepts on every pair, every task, and every seed.

\paragraph{Multi-judge panel.} Three out-of-pool judges label each concept in one member's support against the closest concept in another's as synonym, related, or unique (Table~\ref{tab:judge}). Synonym rates stay at $0.05$--$0.15$, so the disjoint supports are genuinely distinct rather than rephrasings.

\begin{table}[!htb]
\centering
\small
\begin{tabular}{@{}llcccc@{}}
\toprule
Task & pair & synonym & related & unique & dist. \\
\midrule
SST-2 & within & 0.071 & 0.596 & 0.333 & 3.8 \\
 & cross & 0.085 & 0.439 & 0.476 & 4.0 \\
AGNews & within & 0.052 & 0.564 & 0.383 & 3.9 \\
 & cross & 0.146 & 0.484 & 0.370 & 3.7 \\
\bottomrule
\end{tabular}
\caption{Distinctness panel. Within = two heads of one set; cross = heads from different LLM libraries. Calibration (a list against itself) returns synonym rate $1.00 \pm 0.00$ on both tasks.}
\label{tab:judge}
\end{table}

\paragraph{Cluster-merge threshold sweep.} Merging any two concepts whose cosine exceeds $\tau$ and recomputing $D_{\mathrm{support}}$ shows disjointness survives realistic synonym merging (Table~\ref{tab:merge}). Only at $\tau{=}0.5$, which also erases $71$--$81\%$ of the pool, does $D$ fall to $0.54$--$0.86$, and that drop is mechanical because merging shrinks the pool for all members at once. A random-relabeling null gives $|z| < 2.3$, so merging does not expose member-specific hidden synonyms.

\begin{table}[!htb]
\centering
\small
\begin{tabular}{@{}lcccc@{}}
\toprule
merge $\tau$ & Medical & CFPB & MTSamples & HateXplain \\
\midrule
none & 0.903 & 0.981 & 1.000 & 1.000 \\
0.90 & 0.900 & 0.975 & 1.000 & 1.000 \\
0.80 & 0.885 & 0.958 & 0.997 & 0.998 \\
0.70 & 0.832 & 0.892 & 0.991 & 0.966 \\
0.60 & 0.736 & 0.778 & 0.945 & 0.885 \\
0.50 & 0.543 & 0.570 & 0.858 & 0.724 \\
\bottomrule
\end{tabular}
\caption{$D_{\mathrm{support}}$ after merging concepts with cosine $\geq \tau$ (M=5).}
\label{tab:merge}
\end{table}

\paragraph{Distinctness judge prompt.} The panel receives the prompt in Listing~\ref{lst:distinct} for every pair of members, with the task name and the two concept lists substituted at run time.

\paragraph{Predictive multiplicity is the visible tip.} While rationale multiplicity is maximal, predictive multiplicity is small (Table~\ref{tab:predmult}). Ambiguity, the fraction of test instances on which the three members disagree, stays at $0.07$--$0.20$, and the discrepancy against the majority vote is smaller still. The members reach nearly identical predictions through disjoint rationales.

\begin{table}[!htb]
\centering
\small
\begin{tabular}{@{}lccc@{}}
\toprule
Task & ambiguity & pair disagree & discrepancy \\
\midrule
Medical & 0.118 & 0.080 & 0.051 \\
CFPB & 0.122 & 0.083 & 0.065 \\
MTSamples & 0.074 & 0.049 & 0.033 \\
HateXplain & 0.199 & 0.134 & 0.101 \\
\bottomrule
\end{tabular}
\caption{Predictive multiplicity at $M{=}3$. Ambiguity is the fraction of instances with a conflicting prediction across the set; discrepancy is the largest fraction any member flips against the majority vote.}
\label{tab:predmult}
\end{table}

\paragraph{Concept intervention.} We test whether each member decides through its own support by intervening on one member's concepts at a time. On the sets of the main table and on the $\alpha{=}0$ arm of the component ablation, we take member $m$'s five or ten most important concepts, or its whole support, and replace these concept activations with their training-set means in every member of the set. The classifier reads the activations directly, so we compute each member's new predictions exactly from its saved activations, weights, and biases. Table~\ref{tab:interv} reports the share of test predictions that change, for member $m$ and for the other members.

Two PluralCBM results follow directly from the construction. The other members change no prediction because they give these concepts zero weight, and replacing a member's whole support makes its logits constant, so it predicts a single class. The $\alpha{=}0$ arm shows what this separation removes. Its supports overlap, so replacing one member's whole support also changes $3.2$--$20.4\%$ of the other members' predictions on average, and up to $53.5\%$ for a single member. Partial interventions separate the two arms less: with only the top five or ten concepts replaced, the other $\alpha{=}0$ members change at most $0.8\%$ of their predictions on average. Within a PluralCBM member, the top concepts carry more of the decision. Replacing its ten most important concepts changes $4.6$--$25.7\%$ of its own predictions and lowers its accuracy by $2.0$--$9.5$ points, against $2.0$--$5.5\%$ and at most $2.1$ points in the $\alpha{=}0$ arm. These results show that each member's decision runs through its own concepts at the classifier level. They do not show that concepts in different supports carry independent information, since such concepts can remain statistically correlated.

\begin{table}[!htb]
\centering
\small
\setlength{\tabcolsep}{2.4pt}
\begin{tabular}{@{}llccccc@{}}
\toprule
 & & \multicolumn{3}{c}{Intervened member} & \multicolumn{2}{c}{Other members} \\
\cmidrule(lr){3-5}\cmidrule(lr){6-7}
Task & Arm & top 5 & top 10 & support & top 10 & support \\
\midrule
Medical & PluralCBM & .111 & .257 & .887 & .000 & .000 \\
 & $\alpha{=}0$ & .030 & .055 & .807 & .006 & .204 \\
CFPB & PluralCBM & .044 & .159 & .807 & .000 & .000 \\
 & $\alpha{=}0$ & .034 & .053 & .780 & .007 & .129 \\
MTSamples & PluralCBM & .040 & .046 & .730 & .000 & .000 \\
 & $\alpha{=}0$ & .013 & .020 & .755 & .003 & .032 \\
HateXplain & PluralCBM & .063 & .142 & .642 & .000 & .000 \\
 & $\alpha{=}0$ & .033 & .051 & .577 & .008 & .158 \\
\bottomrule
\end{tabular}
\caption{Share of test predictions that change when one member's top five or ten concepts, or its whole support, are replaced by their training means (mean over three seeds and all members).}
\label{tab:interv}
\end{table}

\FloatBarrier
\section{Robustness and Scaling}

The exact disjointness holds across four encoders (Table~\ref{tab:backbone}); the two comparison arms stay far below on every backbone. Disjointness is a property of the method, not of a particular encoder.

\begin{table}[!htb]
\centering
\small
\begin{tabular}{@{}llccc@{}}
\toprule
Task & backbone & $\alpha{=}0$ & Rashomon CBM & \textbf{Ours} \\
\midrule
CFPB & bert & 0.353 & 0.343 & \textbf{1.000} \\
 & distilroberta & 0.352 & 0.345 & \textbf{1.000} \\
 & roberta & 0.272 & 0.660 & \textbf{1.000} \\
 & simcse & 0.382 & 0.512 & \textbf{1.000} \\
HateXplain & bert & 0.322 & 0.332 & \textbf{1.000} \\
 & distilroberta & 0.448 & 0.433 & \textbf{1.000} \\
 & roberta & 0.606 & 0.188 & \textbf{1.000} \\
 & simcse & 0.331 & 0.191 & \textbf{1.000} \\
Medical & bert & 0.029 & 0.023 & \textbf{1.000} \\
 & distilroberta & 0.014 & 0.029 & \textbf{1.000} \\
 & roberta & 0.055 & 0.032 & \textbf{1.000} \\
 & simcse & 0.028 & 0.027 & \textbf{1.000} \\
MTSamples & bert & 0.516 & 0.348 & \textbf{0.984} \\
 & distilroberta & 0.366 & 0.357 & \textbf{1.000} \\
 & roberta & 0.248 & 0.532 & \textbf{1.000} \\
 & simcse & 0.388 & 0.571 & \textbf{0.999} \\
\bottomrule
\end{tabular}
\caption{$D_{\mathrm{support}}$ at $M{=}3$ across four backbones and three seeds. Our method is reported at its deployment checkpoint, the final fully sparsified model, since restoring an earlier best-validation checkpoint would understate its disjointness. The two comparison arms are reported at their best-validation checkpoint. Our method reaches exact disjointness on every backbone, while both arms stay far below.}
\label{tab:backbone}
\end{table}

\paragraph{Five members.} At $M = 5$, with the same backbone, pool, and deployment convention, the set stays fully disjoint at a modest accuracy cost (Table~\ref{tab:m5}).

\begin{table}[!htb]
    \centering
    {\small
    \setlength{\tabcolsep}{1mm}
    \begin{tabular}{@{}lccccc@{}}
        \toprule
        Task & \shortstack{$D_{\mathrm{support}}$\\(floor)} & $\bar{S}$ & Shared & \shortstack{Set accuracy} & \shortstack{Cost vs.\\black box} \\
        \midrule
        Medical    & \textbf{1.000} (.95) & 41 & 0 & $.607 \pm .009$ & 2.6 pt  \\
        CFPB       & \textbf{1.000} (.90) & 19 & 0 & $.800 \pm .004$ & 4.8 pt  \\
        MTSamples  & \textbf{1.000} (.97) & 41 & 0 & $.829 \pm .010$ & 7.9 pt* \\
        HateXplain & \textbf{1.000} (.95) & 28 & 0 & $.680 \pm .001$ & 1.0 pt  \\
        \bottomrule
    \end{tabular}}
    \caption{Results at $M = 5$ (mean over three seeds). $\bar{S}$ is the mean support size and the parenthetical is the analytic random floor. The starred MTSamples cost reflects its small 122-instance test set.}
    \label{tab:m5}
\end{table}

\FloatBarrier
\section{Governance Details}

\begin{figure}[!htb]
    \centering
    \includegraphics[width=\columnwidth]{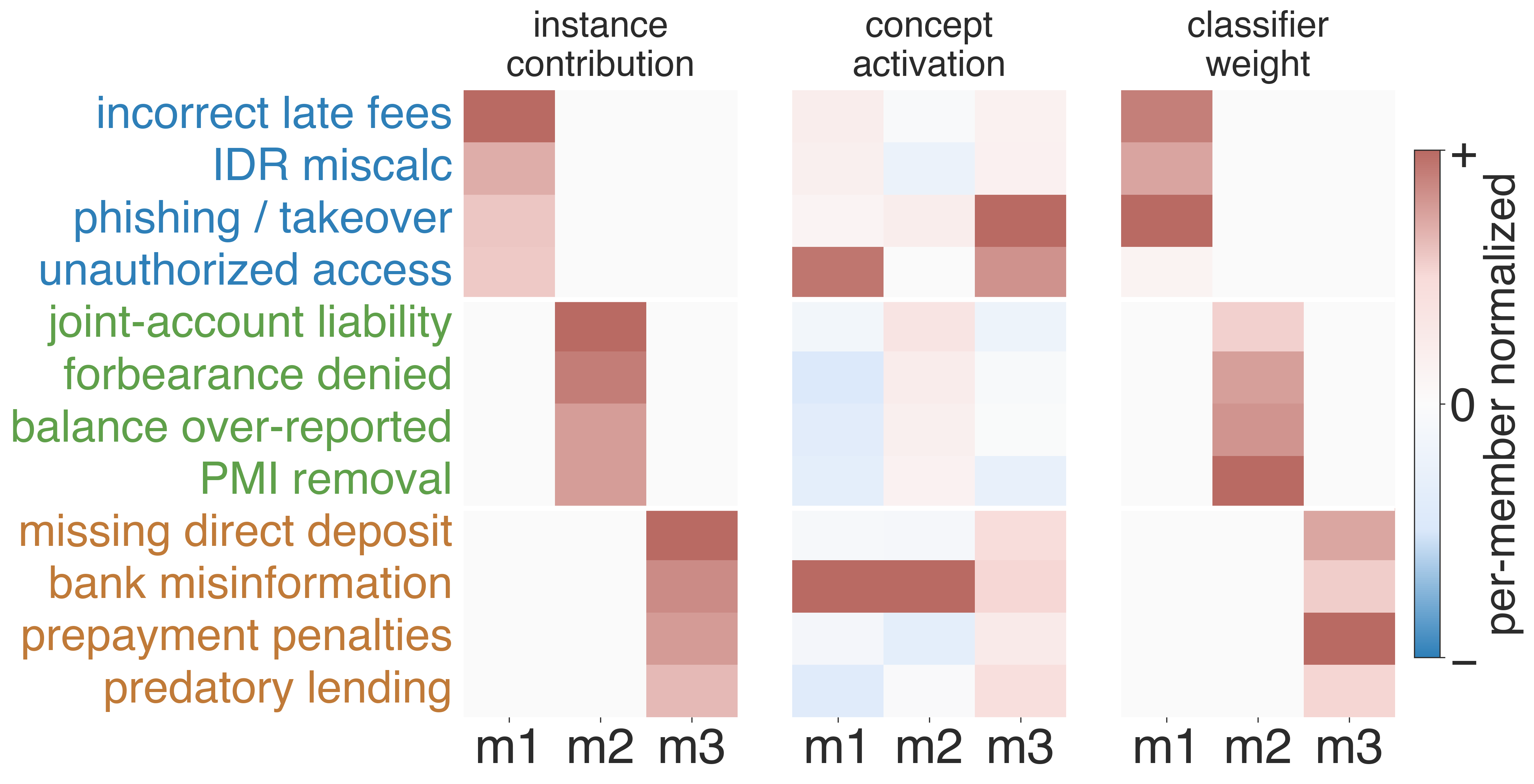}
    \caption{Rationale multiplicity on one prediction. Three members classify the same CFPB complaint correctly through disjoint concept supports.}
    \label{fig:instance}
\end{figure}

\paragraph{Rationale multiplicity on one prediction.} Three members classify the same CFPB complaint correctly, yet the instance-contribution panel splits into three disjoint blocks, so each member reads the decision through its own concepts (Fig.~\ref{fig:instance}). One rests on fee and fraud concepts such as late fees and phishing, another on loan-servicing concepts such as joint-account liability and PMI removal, a third on banking-conduct concepts such as bank misinformation and predatory lending. Every member activates these concepts, as the middle panel shows, yet each weights a disjoint subset, so what differs is not what they perceive but what they rely on. All three are correct, and all three are legitimate readings of the same complaint. The model does not have one rationale but several, and which one a single-model pipeline delivers is an accident of training that the whole set turns into a governance resource.

\onecolumn
\raggedbottom
\FloatBarrier
\section{Prompt Templates}

The pipeline uses three fixed prompts, collected here at full width for readability. Listing~\ref{lst:gen} generates the concepts, Listing~\ref{lst:quality} audits their quality, and Listing~\ref{lst:distinct} judges the semantic distinctness of two members' supports.

\noindent\begin{minipage}{\linewidth}
\begin{lstlisting}[style=promptbox]
Here are some examples of key features that are often present in a negative movie rating. Each feature is shown between the tag <example></example>.
<example>Flat or one-dimensional characters.</example>
<example>Uninteresting cinematography.</example>
<example>Lack of tension-building scenes.</example>
<example>Lack of emotional impact.</example>
List 100 other different important features that are often present in a negative movie rating. Need to follow the template above, i.e. <example>features</example>.
\end{lstlisting}
\captionof{listing}{Concept-generation prompt of CB-LLM (Sun et al.\ 2025), used verbatim, shown for one SST-2 class. Each class uses the same template with its own four in-context examples.}
\label{lst:gen}
\end{minipage}

\bigskip

\noindent\begin{minipage}{\linewidth}
\begin{lstlisting}[style=promptbox]
You are auditing candidate CONCEPTS used to build an interpretable text classifier (a Concept Bottleneck Model) for {task}. The concepts below are all intended for the class '{cls}'. For EACH concept, rate it 1-5 on four dimensions:
- clarity: 1=garbled/vague, 5=clear and well-formed.
- specificity: 1=just a generic restatement of the class label, 5=a specific, concrete feature.
- meaningfulness: 1=irrelevant/useless for this task, 5=a clearly meaningful, useful feature a human would recognize.
- leakage: 1=NOT label leakage (a genuine feature), 5=essentially just paraphrases the class label (so using it would be 'cheating').
Return ONLY a JSON array, one object per concept, in order, like [{"i":0,"clarity":5,"specificity":4,"meaningfulness":5,"leakage":1}, ...]. No prose.

Concepts:
{items}
\end{lstlisting}
\captionof{listing}{Concept-quality judge prompt, given to each of the three out-of-pool judges, with \texttt{\{task\}}, \texttt{\{cls\}}, and \texttt{\{items\}} substituted at run time.}
\label{lst:quality}
\end{minipage}

\bigskip

\noindent\begin{minipage}{\linewidth}
\begin{lstlisting}[style=promptbox]
You are comparing how two equally-accurate text classifiers explain their decisions on the SAME task: {task}. Each classifier relies on its own short list of human-readable concepts. By construction the two lists share NO identical strings -- but they may still express the SAME underlying ideas in different words. Judge rigorously whether the two explanations are genuinely DIFFERENT or merely the SAME concepts rephrased.

For EACH concept in List A, find the single closest-meaning concept in List B and label the relationship:
- "synonym": essentially the SAME meaning, interchangeable for this task (e.g. "poor acting performances" ~ "weak, wooden acting").
- "related": clearly overlapping but a MEANINGFULLY distinct feature (e.g. "poor acting" vs "clunky dialogue" -- both negative craft, but different).
- "unique": no concept in List B expresses the same idea.
Be strict: label "synonym" only if a human auditing these two models would say the two concepts mean the same thing.

Then give one overall SEMANTIC DISTINCTNESS score 1-5 for the PAIR:
- 1 = near-duplicate lists, just reworded (almost every A concept has a synonym in B).
- 3 = substantial overlap, but each list has several genuinely unique concepts.
- 5 = genuinely different explanations (few/no synonyms; the two models reason with different concept vocabularies).

List A ({na} concepts):
{listA}

List B ({nb} concepts):
{listB}

Return ONLY this JSON, no prose:
{"matches":[{"a":"<A concept>","b":"<closest B concept or null>","rel":"synonym|related|unique"}, ... one per A concept ...],"n_synonym":<int>,"n_related":<int>,"n_unique":<int>,"distinctness":<1-5>,"note":"<=15 words"}
\end{lstlisting}
\captionof{listing}{Semantic-distinctness judge prompt, given to the panel for every pair of members, with the task name and the two concept lists substituted at run time.}
\label{lst:distinct}
\end{minipage}

\end{document}